\documentclass{article}

\usepackage{iclr2027_conference,times}

\usepackage{booktabs}
\usepackage{graphicx}
\usepackage{wrapfig}
\usepackage{algorithm}
\usepackage{algpseudocode}
\usepackage[hidelinks]{hyperref}
\usepackage{url}

\usepackage{amsmath,amsfonts,bm}

\def\eqref#1{equation~\ref{#1}}

\def\1{\bm{1}}

\DeclareMathAlphabet{\mathsfit}{\encodingdefault}{\sfdefault}{m}{sl}
\SetMathAlphabet{\mathsfit}{bold}{\encodingdefault}{\sfdefault}{bx}{n}

\title{GhostMatch: Validation-Free Online Batch Selection
for LLM Training via Submodular Gradient Matching}

\author{Reza Vafaee \\
Department of Computer Science \\
Boston College \\
\texttt{vafaee@bc.edu}
\And
Usman A. Khan \\
Department of Computer Science \\
Boston College \\
\texttt{khaus@bc.edu}
}

\newtheorem{theorem}{Theorem}
\newtheorem{lemma}{Lemma}
\newtheorem{corollary}{Corollary}
\newtheorem{proposition}{Proposition}
\newtheorem{assumption}{Assumption}

\hypersetup{
    pdftitle={GhostMatch: Validation-Free Online Batch Selection
    for LLM Training via Submodular Gradient Matching},
    pdfauthor={Reza Vafaee and Usman A. Khan}
}

\iclrfinalcopy

\begin{document}

\setlength{\parindent}{0pt}
\setlength{\tabcolsep}{0pt}

\maketitle

\setlength{\parindent}{1em}
\setlength{\tabcolsep}{6pt}

\fancyhead{}
\fancyhead[L]{Preprint}

\begin{abstract}
    Online batch selection reduces LLM training cost by replacing a candidate
    batch with a smaller informative subset. Existing selection methods often rely on
    held-out validation data, while their objectives may lack
    approximation guarantees. We introduce GhostMatch, a validation-free
    method that selects a weighted subset to preserve the gradient geometry
    of the current candidate batch. Casting this problem as facility location
    in gradient space yields a monotone submodular objective, so greedy
    selection achieves the classical~${(1-1/e)}$ approximation guarantee. We also provide a nonconvex convergence analysis that directly relates the optimization error from subset selection to its gradient representation error. We use ghost inner products to compute the exact pairwise gradient geometry
    needed for facility-location selection without materializing per-example
    gradients. Across four LLM fine-tuning
    configurations from 1.1B to 8B parameters, GhostMatch remains competitive
    with validation-guided methods while using no held-out data and training
    on only half of each candidate batch, including outperforming the validation-guided OPUS baseline on Mistral-7B ($0.609$ vs.\ $0.572$ F1). A controlled ablation further shows that exact gradient geometry consistently outperforms an approximate alternative. Code and experimental artifacts are available at \url{https://github.com/rvafaee/GhostMatch}.
\end{abstract}

\section{Introduction}
\label{sec:introduction}

Fine-tuning large language models (LLMs) on instruction-following and
task-specific data is computationally expensive, and not every example in a
training batch contributes equally to a given optimization step. Online
batch selection reduces this cost by scoring a larger candidate batch at
each step and training only on a smaller, more informative subset,
improving convergence and downstream performance relative to training on
randomly sampled batches of the same size
\citep{loshchilov2015online,katharopoulos2018not}. Because evaluating every
possible subset of a candidate batch is combinatorially intractable,
selection methods in this line of work uniformly rely on greedy subset
construction, which is efficient but is only as reliable as the
combinatorial structure of the objective it greedily maximizes. When that
objective is monotone submodular, greedy selection carries a classical
worst-case approximation guarantee \citep{nemhauser1978analysis}; without
such structure, it is an uncertified heuristic whose empirical performance
on one set of batches provides no guarantee for another.

The strongest recent methods in this space, GREATS \citep{wang2024greats} and OPUS \citep{wang2026opus}, score candidates by
their estimated effect on a held-out validation set, using ghost inner
products to make this tractable at LLM scale. Both are effective in
practice, but both depend on a validation set that already reflects the
target task, an assumption that does not always hold, for instance in
continual fine-tuning or multi-task settings where the evaluation criteria
are not fixed in advance. Both methods are also greedy over a
Taylor-approximated validation-utility score; in
Appendix~\ref{app:greats-nonsubmodularity}, we show this score is not
submodular in general, so neither method's greedy selection carries an
approximation guarantee.

We introduce GhostMatch, an online batch selection method that removes both
limitations. Rather than scoring candidates against an external validation
target, GhostMatch selects a weighted subset of the candidate batch that
best reconstructs the batch's own gradient, posed as a facility-location
problem over candidate gradients and computed using the same ghost
inner-product machinery as GREATS, without requiring validation data or
advance knowledge of the downstream task
(Sections~\ref{sec:ghost}--\ref{sec:submodular}). Facility location is
monotone submodular, so greedy selection for GhostMatch retains the
classical~${(1-1/e)}$ approximation guarantee. We complement this
combinatorial guarantee with a nonconvex stationarity bound
(Section~\ref{sec:convergence}) that relates the optimization error of
training on the selected subset to the quality of its gradient
representation, recovering standard mini-batch SGD convergence guarantees as this
representation error vanishes.

We evaluate GhostMatch across multiple fine-tuning configurations spanning
several model scales and task types, comparing it against validation-directed
selection methods and against standard training on the full candidate
batch. Validation-directed methods have access to a held-out sample from
the target domain, information GhostMatch does not use, so it is
unsurprising that they are often the strongest performers, and our results
confirm this. The finding worth reporting is what happens without that
advantage. GhostMatch, using no validation data, remains competitive with
the strongest validation-directed methods, and despite training on only
half of each candidate batch, often closely tracks or exceeds training on
the full batch that its selected gradient is designed to approximate.

\paragraph{Contributions.}
\begin{itemize}
    \item \textbf{GhostMatch}, a validation-free online batch selection method
    that formulates representative subset selection as facility location over
    ghost-computed candidate-batch gradients (Section~\ref{sec:submodular}).
    
    \item A \textbf{submodularity guarantee for GhostMatch}. Because its
    facility-location objective is monotone submodular, greedy selection
    inherits the classical~${(1-1/e)}$ approximation guarantee
    \citep{nemhauser1978analysis}. We show this guarantee does \emph{not}
    extend to GREATS' Taylor-approximated validation-utility score
    (Proposition~\ref{prop:greats-nonsubmodular},
    Appendix~\ref{app:greats-nonsubmodularity}), a gap that applies equally to
    OPUS, despite both methods also relying on greedy selection.
    
    \item A \textbf{nonconvex convergence bound}
    (Theorem~\ref{thm:approximate-gradient-convergence}) relating the
    optimization error of training on a selected subset to that subset's
    gradient-representation error, specialized for GhostMatch in
    Corollary~\ref{cor:ghostmatch-convergence}, which recovers standard
    mini-batch SGD convergence rates as representation error vanishes.

    \item A \textbf{linear convergence guarantee under the
    Polyak--\L{}ojasiewicz condition}
    (Theorem~\ref{thm:ghostmatch-pl}, Appendix~\ref{app:pl-convergence}),
    showing that GhostMatch's expected objective suboptimality contracts
    linearly to a neighborhood whose size is controlled explicitly by
    mini-batch sampling variance and subset representation error.

    \item An \textbf{empirical evaluation} across four model-task
    configurations showing that GhostMatch remains competitive with
    validation-directed baselines despite using no validation data; a
    controlled ablation showing that GhostMatch's exact gradient geometry
    consistently improves downstream performance relative to its zeroth-order
    counterpart at the main training horizons when the selection objective
    and rule are held fixed; and a characterization of a cold-start setting
    in which full-batch training is initially strongest, with extended-horizon
    experiments showing that this advantage is transient
    (Section~\ref{sec:experiments} and
    Appendix~\ref{app:extended-horizon}).
\end{itemize}

\section{Related Work}
\label{sec:related}

Classical coreset methods such as CRAIG \citep{mirzasoleiman2020coresets}
and GRAD-MATCH \citep{killamsetty2021grad} select weighted subsets whose
aggregate gradient approximates that of a larger training set, with CRAIG
framing this as a facility-location problem, the same structure
GhostMatch adopts. Both target offline or epoch-level selection and do
not address the per-step, LLM-scale setting considered here, where
materializing per-example gradients for a full training set is
infeasible.

The dominant approach to online LLM batch selection is validation-directed.
GREATS \citep{wang2024greats} scores candidates by their estimated effect
on a held-out validation loss, computed efficiently with ghost inner
products. 
OPUS \citep{wang2026opus}, developed for LLM pretraining, extends this
with a Gram-matrix redundancy penalty and an optimizer-aware
preconditioning term.
Both are effective given a
representative validation set, but both select greedily over a
second-order Taylor approximation of validation utility. We show in
Appendix~\ref{app:greats-nonsubmodularity} that this approximation is not
monotone submodular for GREATS, and expect the same gap for OPUS's
analogous term, so neither method's greedy selection carries an
approximation guarantee.

CoLM \citep{nguyen2025mini} is the closest validation-free alternative.
It performs selection separately within each sufficiently large source in
the data mixture. A source can correspond to a data group such as an
instruction category; when source labels are unavailable, CoLM instead
constructs sources by clustering model hidden states. Examples from small
sources are retained in full.
CoLM also selects over a sparsified, zeroth-order gradient estimate rather
than an exact one. GhostMatch applies one selection directly to the full
batch with no source labels, using exact ghost gradients throughout, a
difference our ablation in Section~\ref{sec:ablation} suggests matters
for CoLM as well.

GhostMatch is, to our knowledge, the first method to combine
validation-free online LLM selection, ghost-computed gradient geometry,
and a monotone submodular selection objective. This structure gives
greedy selection the classical~${(1-1/e)}$ approximation guarantee. We
further provide a nonconvex stationarity bound that ties the optimization
error induced by subset selection to the representation cost realized by
the selected subset, recovering the standard mini-batch SGD bound as that
cost vanishes.

\noindent \textbf{Notation.} Sans-serif capital letters, such as $\mathsf{S}$, denote
finite sets, and ${|\mathsf{S}|}$ denotes the cardinality of ${\mathsf{S}}$.
For a positive integer $n$, we write ${[n] = \{1,\ldots,n\}}$. Bold capital
letters, such as $\mathbf{G}$, denote matrices, and bold lowercase
letters, such as $\mathbf{w}$, denote vectors. Scalar quantities are
written in ordinary lowercase, such as $\eta$, $k$, and $\gamma$. 
$\lceil x\rceil$ denotes the ceiling of the real number $x$.
For a vector $\mathbf{x}$, $\|\mathbf{x}\|$ denotes its Euclidean norm, and
$\langle \mathbf{x},\mathbf{y}\rangle = \mathbf{x}^{\top}\mathbf{y}$
denotes the standard inner product.

\section{Problem Formulation}
\label{sec:problem}

We study online subset selection during the training of a large language
model, including the fine-tuning setting evaluated in this paper. Let
$\mathsf{D} = \{z_i\}_{i=1}^n$ denote the training set and let
$\ell(\mathbf{w},z)$ denote the loss of parameters $\mathbf{w}$ on example
$z$, giving the empirical risk
$f(\mathbf{w}) = \frac{1}{n}\sum_{z\in\mathsf{D}}\ell(\mathbf{w},z)$.
Standard mini-batch training estimates $\nabla f(\mathbf{w})$ using a
randomly sampled batch, updating parameters in the direction of that
batch's mean gradient. Our goal is to obtain an equally good gradient
estimate from a smaller, more carefully chosen set of examples, reducing
the number of forward and backward passes required per optimization step.

At iteration $t$, a candidate batch $\mathsf{B}_t \subseteq \mathsf{D}$ of
size $b$ is sampled, and each example $z_i \in \mathsf{B}_t$ has gradient
$\mathbf{g}_{t,i} = \nabla_{\mathbf{w}}\ell(\mathbf{w}_t,z_i)$ at the
current parameters $\mathbf{w}_t$. Training on the full candidate batch
would use the mean gradient
$\overline{\mathbf{g}}_t =
\frac{1}{b}\sum_{z_i\in\mathsf{B}_t}\mathbf{g}_{t,i}$,
which we treat as the reference update direction that a smaller, selected
subset should reproduce. The candidate batch thus serves as the
per-iteration stochastic approximation to the full training set; performing
selection directly over $\mathsf{D}$ at every update would require
considering all $n$ training examples and would defeat the purpose of
scalable online selection.

To reproduce $\overline{\mathbf{g}}_t$ from fewer examples, we select a
subset $\mathsf{S}_t \subseteq \mathsf{B}_t$ with $|\mathsf{S}_t| = k < b$
and assign each selected example $z_j \in \mathsf{S}_t$ a nonnegative
weight $\gamma_{t,j}$. A single selected example generally cannot stand in
for several unselected ones without being reweighted to compensate for
the examples it represents, so we require the weights to satisfy
${\sum_{z_j\in\mathsf{S}_t}\gamma_{t,j} = b}$. This normalization ensures
the weighted subset gradient
${\widehat{\mathbf{g}}_t = \frac{1}{b}\sum_{z_j\in\mathsf{S}_t}\gamma_{t,j}\mathbf{g}_{t,j}}$
is directly comparable to $\overline{\mathbf{g}}_t$, rather than merely an
average over a smaller sample.

Following gradient-coreset and gradient-matching methods
\citep{mirzasoleiman2020coresets,killamsetty2021grad}, we formalize
subset selection as choosing the weighted subset whose gradient best
approximates that of the full candidate batch,
\begin{equation}
    \min_{\substack{\mathsf{S}\subseteq\mathsf{B}_t,\ |\mathsf{S}|=k \\ \gamma_j\geq 0,\ \sum_{z_j\in\mathsf{S}}\gamma_j=b}}
    \Big\|
        \overline{\mathbf{g}}_t
        -
        \frac{1}{b}
        \sum_{z_j\in\mathsf{S}}
        \gamma_j\mathbf{g}_{t,j}
    \Big\|.
    \label{eq:gradient-matching}
\end{equation}
Problem~\eqref{eq:gradient-matching} is a joint combinatorial and
continuous optimization over which examples to select and how to weight
them, and solving it exactly requires searching over all
$\binom{b}{k}$ subsets. Section~\ref{sec:submodular} shows that a
particular choice of weighting rule reduces this joint problem to a
purely combinatorial one with a tractable and provably good solution.

\section{Efficient Gradient Geometry via Ghost Inner Products}
\label{sec:ghost}

The gradient-matching problem in \eqref{eq:gradient-matching} is written
in terms of the per-example gradients of the candidate batch. For modern
LLMs, explicitly constructing and storing these model-sized gradient
vectors would make online selection prohibitively expensive. Instead, we
represent the candidate gradients through their pairwise inner products,
collected in a compact $b\times b$ Gram matrix. As shown below, this
matrix determines the norms and pairwise distances between candidate
gradients, which are the quantities needed by the selection construction
developed in the next section. We then show how ghost inner products
compute this Gram matrix without materializing the underlying per-example
gradients.

Let
$p$ denote the number of trainable parameters and collect the
per-example gradients of the candidate batch into
$\mathbf{G}_t\in\mathbb{R}^{b\times p}$, whose $i$th row is
$\mathbf{g}_{t,i}^{\top}$. We define
$\mathbf{K}_t=\mathbf{G}_t\mathbf{G}_t^{\top}\in\mathbb{R}^{b\times b}$,
with entries
\[
    (\mathbf{K}_t)_{ij}
    = \langle \mathbf{g}_{t,i},\mathbf{g}_{t,j}\rangle,
    \qquad
    \|\mathbf{g}_{t,i}-\mathbf{g}_{t,j}\|^2
    =
    (\mathbf{K}_t)_{ii}+(\mathbf{K}_t)_{jj}
    -2(\mathbf{K}_t)_{ij}.
\]
The pairwise Euclidean geometry of the candidate gradients is fully
determined by this $b\times b$ matrix $\mathbf{K}_t$, without requiring
access to the $p$-dimensional gradient vectors themselves. It remains to
show that $\mathbf{K}_t$ can be computed without first materializing
those gradients, which we do next.

We compute $\mathbf{K}_t$ using the ghost inner-product technique
developed for LLM training in GREATS \citep{wang2024greats}, which
follows directly from the structure of backpropagation through a linear
layer. Consider a linear layer ${\mathbf{y}=\mathbf{W}\mathbf{x}}$, and let
${\boldsymbol{\theta}_i=\nabla_{\mathbf{y}_i}\ell_i}$ denote the
backpropagated signal associated with example $i$, so that its gradient
with respect to $\mathbf{W}$ is the outer product
$\nabla_{\mathbf{W}}\ell_i=\boldsymbol{\theta}_i\mathbf{x}_i^{\top}$. The
inner product between the parameter gradients of two examples then
factorizes as
\begin{equation}
    \left\langle
        \nabla_{\mathbf{W}}\ell_i,
        \nabla_{\mathbf{W}}\ell_j
    \right\rangle_F
    =
    \langle\boldsymbol{\theta}_i,\boldsymbol{\theta}_j\rangle
    \langle\mathbf{x}_i,\mathbf{x}_j\rangle,
    \label{eq:ghost-inner-product}
\end{equation}
where $\langle \mathbf{A},\mathbf{B}\rangle_F
= \operatorname{tr}(\mathbf{A}^{\top}\mathbf{B})$ denotes the Frobenius
inner product. Both $\mathbf{x}_i$ and $\boldsymbol{\theta}_i$ arise
naturally during the forward and backward passes and can be accessed
without ever constructing the parameter gradient itself, so
\eqref{eq:ghost-inner-product} gives the inner product between two
per-example gradients without materializing either one. This
factorization applies to any layer whose trainable parameters enter
linearly, which covers every trainable weight matrix in a standard
transformer, including all attention and MLP projections. Nonlinear
operations such as softmax attention and pointwise activations have no
trainable parameters of their own and therefore require no ghost
decomposition; the only nonlinearity with trainable parameters,
LayerNorm's elementwise gain and bias, enters linearly in those
parameters and admits the same treatment.

For a model with multiple trainable layers, the inner product between
two full parameter gradients is the sum of the corresponding layerwise
inner products. Our experiments train with LoRA parameters, for which we
use the LoRA-specific ghost factorization of GREATS
\citep{wang2024greats}. We therefore obtain the candidate-batch gradient
geometry $\mathbf{K}_t$ directly, without ever materializing model-sized
per-example gradient vectors. Once $\mathbf{K}_t$ is available, every
similarity and distance needed for gradient matching is evaluated
entirely in this $b\times b$ batch geometry, so the high-dimensional
parameter space enters selection only implicitly, through the
ghost-computed Gram matrix.

\section{Submodular Gradient Matching}
\label{sec:submodular}

\subsection{From Gradient Matching to Representative Selection}
\label{sec:representative-selection}

Problem~\eqref{eq:gradient-matching} couples two decisions, which
examples to select and how to weight them. We remove the second decision
by defining the weights directly from the selected subset. The candidate
batch $\mathsf{B}_t$ contains $b$ examples, from which we select a smaller
subset $\mathsf{S}$ of $k$ representatives. Given any such subset, each
example in the candidate batch is assigned to the selected representative
whose gradient is closest to its own. Each selected representative then
receives a weight equal to the number of candidate examples assigned to it.
Thus, once the subset is chosen, its weights are determined automatically.
As shown below, this construction yields a direct upper bound on the
gradient-matching error.

For clarity, write the candidate batch as
${\mathsf{B}_t=\{z_1,\ldots,z_b\}}$. 
Given a subset
${\mathsf{S}\subseteq\mathsf{B}_t}$, assign each candidate $z_i$ to the
selected example in $\mathsf{S}$ whose gradient is closest to its own,
$\sigma_{\mathsf{S}}(i) \in \arg\min_{j:\,z_j\in\mathsf{S}}
\|\mathbf{g}_{t,i}-\mathbf{g}_{t,j}\|$.
For each selected example ${z_j\in\mathsf{S}}$, let
${\mathsf{C}_j:=\{i\in[b]:\sigma_{\mathsf{S}}(i)=j\}}$ denote the
candidates assigned to it, and set ${\gamma_j:=|\mathsf{C}_j|}$. Because
the sets $\{\mathsf{C}_j:z_j\in\mathsf{S}\}$ partition $[b]$, these
weights satisfy ${\sum_{z_j\in\mathsf{S}}\gamma_j=b}$ and are therefore
feasible for \eqref{eq:gradient-matching}.

With this choice of weights,
${\widehat{\mathbf{g}}_t = \frac{1}{b}\sum_{i=1}^{b}\mathbf{g}_{t,\sigma_{\mathsf{S}}(i)}}$,
so
\begin{equation}
    \|\overline{\mathbf{g}}_t-\widehat{\mathbf{g}}_t\|
    =
    \left\|
        \frac{1}{b}
        \sum_{i=1}^{b}
        \bigl(
            \mathbf{g}_{t,i}
            -
            \mathbf{g}_{t,\sigma_{\mathsf{S}}(i)}
        \bigr)
    \right\|
    \leq
    \frac{1}{b}
    \sum_{i=1}^{b}
    \min_{j:\,z_j\in\mathsf{S}}
    \|\mathbf{g}_{t,i}-\mathbf{g}_{t,j}\|,
    \label{eq:representative-bound}
\end{equation}
where the inequality follows from the triangle inequality.

This motivates the representation cost
${c_t(\mathsf{S}) := \sum_{i=1}^{b} \min_{j:\,z_j\in\mathsf{S}} \|\mathbf{g}_{t,i}-\mathbf{g}_{t,j}\|}$,
so that \eqref{eq:representative-bound} gives
${\|\overline{\mathbf{g}}_t-\widehat{\mathbf{g}}_t\| \leq c_t(\mathsf{S})/b}$.
Selecting a subset with small representation cost therefore directly
controls the discrepancy between the weighted subset gradient and the
candidate-batch gradient, and every pairwise distance appearing in
$c_t(\mathsf{S})$ is available from the ghost-computed Gram matrix
$\mathbf{K}_t$ introduced in Section~\ref{sec:ghost}.

\subsection{Facility-Location Reformulation}
\label{sec:facility-location}

We would therefore like to choose a subset of size $k$ that minimizes
$c_t(\mathsf{S})$. This problem can be expressed in a form with a useful
combinatorial structure. Let
${d_{t,ij}:=\|\mathbf{g}_{t,i}-\mathbf{g}_{t,j}\|}$ and
${m_t:=\max_{i,j\in[b]} d_{t,ij}}$. We convert distances to nonnegative
similarities by setting $s_{t,ij}:=m_t-d_{t,ij}$ and define
\begin{equation}
    F_t(\mathsf{S})
    :=
    \sum_{i=1}^{b}
    \max_{j:\,z_j\in\mathsf{S}} s_{t,ij},
    \qquad
    F_t(\emptyset):=0.
    \label{eq:facility-location}
\end{equation}
The function $F_t$ is the classical facility-location objective, where
each candidate contributes according to its similarity to the most
similar selected example. For every nonempty $\mathsf{S}$,
${F_t(\mathsf{S})=b\,m_t-c_t(\mathsf{S})}$, so maximizing $F_t$ is exactly
equivalent to minimizing the representation cost $c_t(\mathsf{S})$.

\begin{proposition}
\label{prop:greedy}
    Let $\mathsf{S}_{\mathrm{G}}$ be the size-$k$ subset returned by greedy
    maximization of~\eqref{eq:facility-location}, and let
    $\mathsf{S}^{\star}$ be an optimal size-$k$ subset. Then~\({F_t(\mathsf{S}_{\mathrm{G}}) \ge (1-1/e)F_t(\mathsf{S}^{\star})}\).
\end{proposition}

\noindent
This follows directly because the facility-location objective in
\eqref{eq:facility-location} is monotone submodular
\citep{cornuejols1977uncapacitated}, and greedy maximization of a
monotone submodular function under a cardinality constraint achieves the
classical~${(1-1/e)}$ approximation guarantee
\citep{nemhauser1978analysis}. Together with \eqref{eq:representative-bound}, this provides an efficient
greedy selection procedure with a formal approximation guarantee on the
facility-location objective; the corresponding bound on representation
cost is given in Appendix~\ref{app:greedy-representation}.

\subsection{Greedy Selection and Weighted Update}
\label{sec:greedy-selection}

We now use the submodular objective in
\eqref{eq:facility-location} to construct the subset at iteration $t$.
Starting from $\mathsf{S}^{(0)}=\emptyset$, we iteratively add the
candidate with the largest marginal increase in $F_t$,
\[
    z_{j^\star}
    \in
    \arg\max_{z_j\in\mathsf{B}_t\setminus\mathsf{S}^{(r)}}
    \left[
        F_t\!\left(\mathsf{S}^{(r)}\cup\{z_j\}\right)
        -
        F_t\!\left(\mathsf{S}^{(r)}\right)
    \right],
\]
and set
$\mathsf{S}^{(r+1)}
=\mathsf{S}^{(r)}\cup\{z_{j^\star}\}$.
After $k$ iterations, the selected subset is
$\mathsf{S}_t:=\mathsf{S}^{(k)}$. All marginal gains are evaluated from
the pairwise similarities already contained in the ghost-computed Gram
matrix $\mathbf{K}_t$, so no per-example parameter gradients need to be
materialized for selection.

Once $\mathsf{S}_t$ is fixed, we recover the representative assignment
defined in Section~\ref{sec:representative-selection}. Each candidate
example is assigned to its nearest selected gradient, and each selected
example $z_j\in\mathsf{S}_t$ receives weight $\gamma_{t,j}$ equal to the
number of candidates assigned to it. The resulting weighted gradient is
$\widehat{\mathbf{g}}_t
=\frac{1}{b}\sum_{z_j\in\mathsf{S}_t}
\gamma_{t,j}\mathbf{g}_{t,j}$,
which approximates the candidate-batch gradient according to
\eqref{eq:representative-bound}.

The weighted update can be implemented without storing the selected
per-example gradients. In practice, we reweight the losses of the
selected examples by $\gamma_{t,j}$ and obtain $\widehat{\mathbf{g}}_t$
through an ordinary backward pass on $\mathsf{S}_t$. For SGD, this
yields the update $\mathbf{w}_{t+1} = \mathbf{w}_t-\eta_t\widehat{\mathbf{g}}_t$;
for adaptive optimizers, $\widehat{\mathbf{g}}_t$ is supplied to the
optimizer in place of the candidate-batch gradient. Algorithm~\ref{alg:ghostmatch}
in Appendix~\ref{app:algorithm} gives the complete procedure.

For larger candidate batches, the greedy stage can be further
accelerated using stochastic greedy selection while retaining a
near-optimal approximation guarantee \citep{mirzasoleiman2015lazier}.
The corresponding stochastic-greedy variant of GhostMatch is given in
Algorithm~\ref{alg:ghostmatch-stochastic} in Appendix~\ref{app:algorithm}.

\section{Convergence Analysis}
\label{sec:convergence}

Section~\ref{sec:submodular} gives GhostMatch a guarantee about
selection, not about training. Greedy facility-location selection
keeps $c_t(\mathsf{S}_t)$ close to the smallest cost any size-$k$
subset could achieve, but nothing said so far tells us what happens
once we actually train on that subset. We answer that question here.
The answer turns out to be simple: the same quantity that bounds how
well GhostMatch represents a batch also bounds how much optimization
suffers for using that representation instead of the batch itself.

Let $\mathbb{E}_t[\cdot]$ denote expectation given everything known up
through iteration $t$, so $\mathbf{w}_t$ is fixed under $\mathbb{E}_t$.
We work under two standard conditions from the theory of stochastic
nonconvex optimization \citep{ghadimi2013stochastic,bottou2018optimization}.

\begin{assumption}[Smooth and lower-bounded objective]
    \label{ass:smoothness}
    $f$ is $L$-smooth and bounded below by $f_\star$. For all
    $\mathbf{u},\mathbf{v}$,
    \({f(\mathbf{u})
        \leq
        f(\mathbf{v})
        +
        \langle \nabla f(\mathbf{v}), \mathbf{u}-\mathbf{v}\rangle
        +
        L/2\|\mathbf{u}-\mathbf{v}\|^2} 
    \), 
    and $f(\mathbf{w})\geq f_\star$ for all $\mathbf{w}$.
\end{assumption}

\begin{assumption}[Unbiased candidate-batch gradient]
    \label{ass:stochastic-gradient}
    There exists $\sigma^2\geq 0$ such that the candidate-batch gradient
    $\overline{\mathbf{g}}_t := \frac{1}{b}\sum_{z_i\in\mathsf{B}_t}\mathbf{g}_{t,i}$
    satisfies $\mathbb{E}_t[\overline{\mathbf{g}}_t] = \nabla f(\mathbf{w}_t)$
    and $\mathbb{E}_t\bigl[\|\overline{\mathbf{g}}_t-\nabla f(\mathbf{w}_t)\|^2\bigr] \leq \sigma^2/b$.
\end{assumption}

GhostMatch does not train on $\overline{\mathbf{g}}_t$. It trains on
the weighted subset gradient $\widehat{\mathbf{g}}_t$ defined in
Section~\ref{sec:problem}, and the gap between the two is what we call
the selection error, $\mathbf{e}_t := \widehat{\mathbf{g}}_t - \overline{\mathbf{g}}_t$.
Writing the update gradient out in full,
\[
    \widehat{\mathbf{g}}_t
    =
    \underbrace{\nabla f(\mathbf{w}_t)}_{\text{true gradient}}
    +
    \underbrace{(\overline{\mathbf{g}}_t - \nabla f(\mathbf{w}_t))}_{\text{sampling error}}
    +
    \underbrace{\mathbf{e}_t}_{\text{selection error}} ,
\]
makes visible exactly what GhostMatch adds on top of ordinary
mini-batch noise. We already know how large this addition can get.
By \eqref{eq:representative-bound}, GhostMatch's representative
weighting scheme guarantees
\begin{equation}
    \|\mathbf{e}_t\| \leq \frac{c_t(\mathsf{S}_t)}{b} =: \rho_t .
    \label{eq:selection-error-bound}
\end{equation}
Nothing here assumes $\mathbf{e}_t$ is zero-mean or independent of the
sampled batch. Neither property holds in general, since the selected
subset is constructed from $\mathsf{B}_t$ itself. Under exact greedy
selection, this dependence is deterministic, while stochastic greedy
introduces additional internal randomness.

\subsection{From a Single Step to a Convergence Rate}
\label{sec:approximate-gradient-convergence}

Before working out what $\rho_t$ buys GhostMatch specifically, it
helps to ask a simpler question first. Suppose we run SGD on any
gradient of the form $\widehat{\mathbf{g}}_t = \overline{\mathbf{g}}_t + \mathbf{e}_t$,
\begin{equation}
    \mathbf{w}_{t+1} = \mathbf{w}_t - \eta_t\widehat{\mathbf{g}}_t,
    \qquad
    \widehat{\mathbf{g}}_t = \overline{\mathbf{g}}_t + \mathbf{e}_t,
    \label{eq:sgd-approximate-update}
\end{equation}
with no further assumption on where $\mathbf{e}_t$ comes from. How
much can this cost us? Proofs for this subsection are given in
Appendix~\ref{app:convergence-proofs}.

\begin{lemma}[One-step descent]
\label{lem:one-step-descent}
Suppose Assumptions~\ref{ass:smoothness} and
\ref{ass:stochastic-gradient} hold. If $\eta_t \leq 1/(4L)$,
\begin{equation}
    \mathbb{E}_t[f(\mathbf{w}_{t+1})]
    \leq
    f(\mathbf{w}_t)
    - \frac{\eta_t}{2}\|\nabla f(\mathbf{w}_t)\|^2
    + \frac{L\eta_t^2\sigma^2}{b}
    + \frac{5\eta_t}{4}\mathbb{E}_t[\|\mathbf{e}_t\|^2].
    \label{eq:one-step-descent}
\end{equation}
\end{lemma}
One step still decreases the loss the way exact gradient descent
would, minus two things. One is the usual cost of sampling, and would
be there regardless of how the batch is used. The other belongs
entirely to $\mathbf{e}_t$. Summing this bound across the run turns a
single-step statement into a statement about the whole trajectory.

\begin{theorem}[Convergence with approximate gradients]
\label{thm:approximate-gradient-convergence}
Suppose Assumptions~\ref{ass:smoothness} and
\ref{ass:stochastic-gradient} hold, and let
$\{\mathbf{w}_t\}_{t=0}^{T}$ evolve according to
\eqref{eq:sgd-approximate-update} with deterministic step sizes
$0<\eta_t\leq1/(4L)$. Let $\Delta_f := f(\mathbf{w}_0) - f_\star$. Then
\begin{equation}
    \frac{\sum_{t=0}^{T-1}\eta_t\,\mathbb{E}\|\nabla f(\mathbf{w}_t)\|^2}{\sum_{t=0}^{T-1}\eta_t}
    \leq
    \frac{2\Delta_f}{\sum_{t=0}^{T-1}\eta_t}
    +
    \frac{2L\sigma^2}{b}\frac{\sum_{t=0}^{T-1}\eta_t^2}{\sum_{t=0}^{T-1}\eta_t}
    +
    \frac{5}{2}\frac{\sum_{t=0}^{T-1}\eta_t\,\mathbb{E}\|\mathbf{e}_t\|^2}{\sum_{t=0}^{T-1}\eta_t}.
    \label{eq:approximate-gradient-convergence}
\end{equation}
\end{theorem}

A small left-hand side is what convergence to a stationary point looks
like. The bound says this quantity stays small as long as three things
stay small, an initialization term that fades on its own, the usual
sampling variance, and the running average of $\mathbb{E}\|\mathbf{e}_t\|^2$.
This final term is precisely the component controlled by GhostMatch.

\subsection{Convergence of GhostMatch}
\label{sec:ghostmatch-convergence}

Plugging $\|\mathbf{e}_t\|^2 \leq c_t(\mathsf{S}_t)^2/b^2$, from
\eqref{eq:selection-error-bound}, into
Theorem~\ref{thm:approximate-gradient-convergence} expresses the
selection-error term directly in terms of GhostMatch's representation
cost.

\begin{corollary}[Convergence of GhostMatch]
\label{cor:ghostmatch-convergence}
Suppose Assumptions~\ref{ass:smoothness} and
\ref{ass:stochastic-gradient} hold, and let
$\{\mathbf{w}_t\}_{t=0}^{T}$ be generated by GhostMatch with
deterministic step sizes $0<\eta_t\leq1/(4L)$. Then
\begin{equation}
    \frac{\sum_{t=0}^{T-1}\eta_t\,\mathbb{E}\|\nabla f(\mathbf{w}_t)\|^2}{\sum_{t=0}^{T-1}\eta_t}
    \leq
    \frac{2\Delta_f}{\sum_{t=0}^{T-1}\eta_t}
    +
    \frac{2L\sigma^2}{b}\frac{\sum_{t=0}^{T-1}\eta_t^2}{\sum_{t=0}^{T-1}\eta_t}
    +
    \frac{5}{2b^2}\frac{\sum_{t=0}^{T-1}\eta_t\,\mathbb{E}\bigl[c_t(\mathsf{S}_t)^2\bigr]}{\sum_{t=0}^{T-1}\eta_t}.
    \label{eq:ghostmatch-convergence}
\end{equation}
\end{corollary}

The proof is a direct substitution, given in
Appendix~\ref{app:convergence-proofs}. To see what it says in practice,
fix a constant step size $\eta_t=\eta\leq1/(4L)$. The corollary
becomes
\begin{equation*}
    \frac{1}{T}\sum_{t=0}^{T-1}\mathbb{E}\|\nabla f(\mathbf{w}_t)\|^2
    \leq
    \frac{2\Delta_f}{\eta T} + \frac{2L\eta\sigma^2}{b}
    + \frac{5}{2b^2T}\sum_{t=0}^{T-1}\mathbb{E}\bigl[c_t(\mathsf{S}_t)^2\bigr] ,
\end{equation*}
and writing $\delta_T^2 := \frac{1}{b^2T}\sum_{t=0}^{T-1}\mathbb{E}\bigl[c_t(\mathsf{S}_t)^2\bigr]$
for the run's average normalized representation error turns this into
\begin{equation}
    \frac{1}{T}\sum_{t=0}^{T-1}\mathbb{E}\|\nabla f(\mathbf{w}_t)\|^2
    \leq
    \frac{2\Delta_f}{\eta T} + \frac{2L\eta\sigma^2}{b} + \frac{5}{2}\delta_T^2 .
    \label{eq:ghostmatch-delta-bound}
\end{equation}
Choosing $\eta = \sqrt{\Delta_f b/(L\sigma^2T)}$ gives a clean rate,~\({\frac{1}{T}\sum_{t=0}^{T-1}\mathbb{E}\|\nabla f(\mathbf{w}_t)\|^2 \leq 4\sqrt{\frac{\Delta_f L\sigma^2}{bT}} + \frac{5}{2}\delta_T^2}\).

Run training long enough and the first term disappears on its own, at
the usual $\mathcal{O}(1/\sqrt{bT})$ pace. What is left is
$\tfrac{5}{2}\delta_T^2$, and it does not go away with more steps. It
only shrinks if GhostMatch's selected subsets get better at
representing the batches they come from.

\paragraph{Discussion.}
Setting $\mathsf{S}_t = \mathsf{B}_t$ sends $\delta_T^2$ to zero and
recovers exactly the ordinary nonconvex mini-batch SGD bound
\citep{ghadimi2013stochastic,bottou2018optimization}, confirming
GhostMatch costs nothing beyond what its own representation error
predicts. This is the point of the section: the same $c_t(\mathsf{S}_t)$
that Section~\ref{sec:facility-location} keeps small combinatorially is
the exact quantity that determines GhostMatch's convergence floor here.
Unlike CoLM's variance-reduction analysis, which shows the coreset's
gradient has lower variance than a random subset of the same size,
this bound substitutes that combinatorial quantity directly into the
general nonconvex stationarity bound. The bound above targets plain
SGD; our experiments also run GhostMatch with adaptive optimizers,
supplying $\widehat{\mathbf{g}}_t$ wherever the optimizer would
otherwise use the full-batch gradient. 

\paragraph{A stronger guarantee under additional structure.}
The rate above is sublinear, as is standard for nonconvex objectives.
If $f$ additionally satisfies the Polyak--\L{}ojasiewicz condition,
Appendix~\ref{app:additional-convergence} shows GhostMatch converges
\emph{linearly} instead, to a neighborhood whose size is set by the
same two error sources, sampling variance and representation cost,
that appear throughout this section.

\section{Experiments}
\label{sec:experiments}

Our experiments address four questions raised by GhostMatch's design:
can a selector using only the current candidate batch compete with
methods that additionally observe validation examples? Does exact
gradient geometry matter for selection quality? Can that geometry be
computed efficiently at LLM scale? And when can selecting a subset be
disadvantageous at a fixed training horizon? Section~\ref{sec:submodular}
shows that GhostMatch approximately minimizes a representation cost,
while Section~\ref{sec:convergence} connects that cost to optimization
error; the experiments test whether these guarantees translate into
useful selection in practice.

\subsection{Experimental Setup}
\label{sec:setup}

We fine-tune TinyLlama-1.1B \citep{zhang2024tinyllama}, Llama-2-7B
\citep{touvron2023llama}, and Mistral-7B \citep{jiang2023mistral7b} on
LESS \citep{xia2024less}, and Llama-3-8B \citep{ai2024llama3} on
Alpaca \citep{taori2023stanford}, evaluating on MMLU
\citep{hendrycks2020measuring}, TyDiQA \citep{clark2020tydi}, and
SamSum \citep{gliwa2019samsum}. Full model--training--evaluation
configurations are given in Appendix~\ref{app:configs-table}, with
additional experimental results in
Appendix~\ref{app:experimental-details} and extended-horizon robustness
checks in Appendix~\ref{app:extended-horizon}.

Our baselines disentangle the effects of subset selection, access to a held-out signal, and gradient approximation. \textbf{Regular} trains on the full candidate batch. \textbf{GREATS} \citep{wang2024greats} approximates the one-step reduction in validation loss by Taylor expansion and greedily selects examples using validation-gradient alignment with a redundancy correction; we compute the required inner products with the same ghost machinery used by GhostMatch. Appendix~\ref{app:greats-nonsubmodularity} shows that its approximate set objective need not be submodular. \textbf{OPUS} \citep{wang2026opus}, originally developed for pretraining,
uses a proxy-directed, redundancy-aware selection objective. We adapt it
to our fine-tuning setting using the same five held-out proxy examples as
GREATS, exact candidate-gradient interactions, an identity preconditioner
for selection, and greedy top-$k$ selection. \textbf{ZeroOrder} is a controlled, validation-free ablation inspired by CoLM's zeroth-order gradient estimation \citep{nguyen2025mini}: it replaces GhostMatch's exact ghost-computed gradient geometry with a zeroth-order estimate while keeping GhostMatch's objective and selection rule unchanged. For a controlled comparison, GREATS and OPUS use the same 5 held-out examples, whereas GhostMatch and ZeroOrder use none. All selection methods choose $k{=}4$ examples from a candidate pool of $2k$; Regular trains on all $2k$.

\subsection{Validation-Free Selection}
\label{sec:main_results}

Table~\ref{tab:main_results} reports downstream performance. Despite
having no validation access, GhostMatch remains competitive on three
of four configurations while training on half the candidate data. On
TinyLlama-1.1B it reaches $5.99$ perplexity, better than Regular
($6.48$) and ZeroOrder ($6.15$), though behind GREATS ($4.98$) and
OPUS ($5.12$). Llama-2-7B is tightly grouped, with perplexities ranging
from $9.38$ to $9.95$. On Mistral-7B, GhostMatch reaches $0.609$ F1,
above Regular ($0.507$), OPUS ($0.572$), and ZeroOrder ($0.585$), and
within $0.040$ of GREATS ($0.648$). Thus, in this configuration,
representing the candidate batch directly in gradient space
outperforms a validation-directed selector despite using no held-out
examples. Appendix~\ref{app:additional-metrics} reports complementary
task metrics, including standard MMLU accuracy.
On Llama-3-8B, Regular performs best and every selection method
underperforms it, including GREATS and OPUS, indicating a regime in
which subset selection is premature at the 300-step training horizon.
Section~\ref{sec:failure_mode} examines this case, while
Appendix~\ref{app:extended-horizon} shows that this early disadvantage
does not persist under longer training.

\begin{table}[t]
\small
\centering
\caption{Main results across four configurations, mean $\pm$ std over
seeds (TinyLlama-1.1B and Llama-2-7B: 2 subjects $\times$ 3 seeds,
$n{=}6$; Mistral-7B and Llama-3-8B: $n{=}2$). Lower is better for
perplexity; higher is better for F1 and ROUGE-1. Bold marks the best
method per column.}
\label{tab:main_results}
\begin{tabular}{lcccc}
\toprule
 & TinyLlama-1.1B & Llama-2-7B & Mistral-7B & Llama-3-8B \\
 & MMLU ppl & MMLU ppl & TyDiQA F1 & SamSum R1 \\
\midrule
Regular    & $6.48{\pm}0.82$ & $9.51{\pm}0.59$ & $0.507{\pm}0.000$ & $\mathbf{0.174{\pm}0.004}$ \\
GREATS     & $\mathbf{4.98{\pm}0.20}$ & $9.63{\pm}0.46$ & $\mathbf{0.648{\pm}0.005}$ & $0.132{\pm}0.001$ \\
GhostMatch & $5.99{\pm}0.62$ & $9.73{\pm}0.55$ & $0.609{\pm}0.026$ & $0.090{\pm}0.006$ \\
OPUS       & $5.12{\pm}0.15$ & $\mathbf{9.38{\pm}0.56}$ & $0.572{\pm}0.004$ & $0.156{\pm}0.008$ \\
ZeroOrder  & $6.15{\pm}0.74$ & $9.95{\pm}0.46$ & $0.585{\pm}0.007$ & $0.036{\pm}0.009$ \\
\bottomrule
\end{tabular}
\end{table}

\subsection{Why Does Exact Gradient Geometry Matter?}
\label{sec:ablation}

Corollary~\ref{cor:ghostmatch-convergence} shows that
gradient-representation error enters directly into the stationarity
bound, so inaccurate geometry can lead to subsets that only appear
representative. ZeroOrder isolates this effect while holding the
selection objective and rule fixed. GhostMatch outperforms it on every
configuration: $5.99$ vs.\ $6.15$ perplexity (TinyLlama-1.1B),
$9.73$ vs.\ $9.95$ (Llama-2-7B), $0.609$ vs.\ $0.585$ F1
(Mistral-7B), and $0.090$ vs.\ $0.036$ ROUGE-1 (Llama-3-8B).
Appendix~\ref{app:ablation-table} shows that this advantage holds in
all $16/16$ matched final evaluations, while
Appendix~\ref{app:exactness-dynamics} shows that it persists in
$39/40$ available checkpoint-level comparisons. These results are consistent with the convergence analysis, showing that more faithful gradient geometry produces better selected updates and, in these experiments, better downstream performance.

\subsection{Cost of Exact Gradient Geometry}
\label{sec:efficiency}

\begin{wrapfigure}{r}{0.52\textwidth}
\centering
\vspace{-0.8em}
\includegraphics[width=\linewidth]{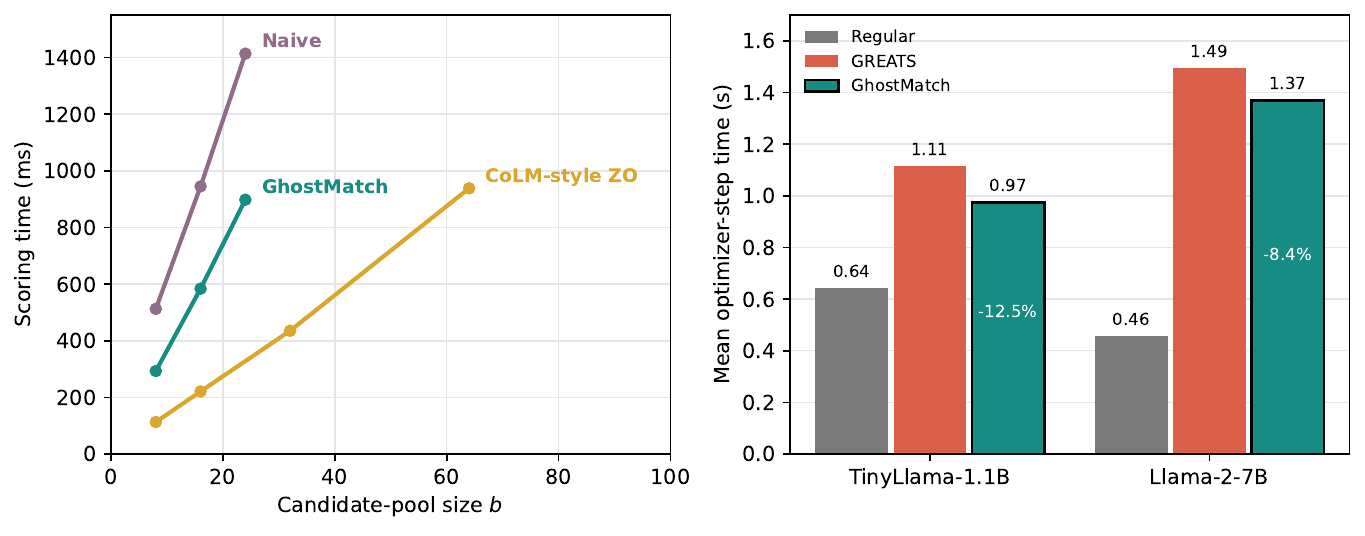}
\caption{\small Left (\emph{scoring microbenchmark}): scoring time vs.\ candidate-pool size $b$ on Phi-2, comparing naive
full-gradient scoring, GhostMatch's ghost inner products, and a
CoLM-style zeroth-order approximation \citep{nguyen2025mini}. Right
(\emph{end-to-end training}): mean optimizer-step wall-clock time for
Regular, GREATS, and GhostMatch on TinyLlama-1.1B and Llama-2-7B. The
percentage inside each GhostMatch bar is its reduction in step time
relative to GREATS at the same model and candidate-pool size (e.g.,
$-12.5\%$ means 12.5\% lower step time).}
\label{fig:efficiency}
\vspace{-0.8em}
\end{wrapfigure}

Figure~\ref{fig:efficiency} measures the computational cost of this
exactness. The scoring microbenchmark uses Phi-2 \citep{phi2},
architecture-matched to CoLM's zeroth-order scorer
\citep{nguyen2025mini}, avoiding a model-size confound.

For the exact-gradient comparison, we report the shared feasible range
$b\in\{8,16,24\}$ on a single L40S, over which GhostMatch is
consistently faster than naive per-example gradient materialization.
The CoLM-style zeroth-order scorer is also shown through $b{=}64$ as a
reference for the computational advantage of approximate geometry.
Thus, ghost inner products substantially reduce the cost of preserving
exact gradient geometry, while the controlled ZeroOrder comparison in
Section~\ref{sec:ablation} quantifies the downstream trade-off incurred
by replacing it with a zeroth-order approximation.

End-to-end timing shows a similar computational advantage over
validation-directed selection. GhostMatch increases mean step time
relative to Regular from $0.64$ to $0.97$\,s on TinyLlama-1.1B and
from $0.46$ to $1.37$\,s on Llama-2-7B, but remains $12.5\%$ and
$8.4\%$ faster than GREATS, respectively, at the same candidate-pool
size. Both methods use ghost inner products, while GREATS additionally
requires computing a validation-gradient signal at each selection
step.

\subsection{A Boundary Case: When Selection Initially Hurts}
\label{sec:failure_mode}

On Llama-3-8B, Regular reaches $0.174$ ROUGE-1, ahead of OPUS
($0.156$), GREATS ($0.132$), GhostMatch ($0.090$), and ZeroOrder
($0.036$), so every method training on half the candidate pool
underperforms full-batch training at the 300-step horizon. The model is
fine-tuned from a raw checkpoint using a chat template it has not
previously seen, suggesting a cold-start regime in which learning the
output format remains important. In this regime, more data can outweigh
better-chosen data, and Regular's full $2k$ candidates outperform every
$k$-sized subset. That GREATS and OPUS also underperform Regular despite
validation access supports this interpretation and identifies a regime
in which aggressive subset selection is not yet beneficial at this
training budget. Extended-horizon results in
Appendix~\ref{app:extended-horizon} show that Regular's early advantage
disappears under longer training, indicating that this boundary case is
transient rather than a persistent limitation of subset selection.

\section{Conclusion and Limitations}
\label{sec:conclusion}

We introduced GhostMatch, a validation free method for online batch
selection that replaces a candidate batch with a weighted subset whose
gradients preserve the batch's geometry. Casting this selection problem
as facility location yields a monotone submodular objective and gives
greedy selection the classical $(1-1/e)$ approximation guarantee. We
then derived a nonconvex stationarity bound in which the resulting
gradient representation error appears explicitly, establishing a direct
link between the combinatorial objective optimized by GhostMatch and
the optimization error induced by subset training. Finally, ghost inner
products provide the required gradient geometry without materializing
model sized gradients for individual examples, making exact
gradient based selection practical at LLM scale.

The current analysis has several important boundaries. 
Our convergence results characterize the optimization effect of gradient
representation error under SGD-style updates and do not provide a direct
guarantee on downstream generalization or on the full dynamics of adaptive
optimizers such as AdamW, which is used in our experiments.
GhostMatch also optimizes representativeness within the
current candidate batch, so its benefit depends on that batch containing
useful information to preserve. Finally, although ghost computation
avoids materializing model sized gradients for individual examples,
constructing exact pairwise gradient geometry still introduces memory
and computation that grow with the candidate pool. These limitations
motivate extensions to adaptive optimizers, larger candidate pools, and
selection objectives that incorporate broader training dynamics.

\section*{Ethics Statement}

This work studies algorithmic methods for online batch selection in LLM
fine-tuning and does not involve human subjects, the collection of new
personal data, or deployment in high-stakes decision-making settings. The
experiments use existing datasets and pretrained language models described
in Section~\ref{sec:experiments}. As with other methods that improve the
efficiency of LLM training, GhostMatch may be used within systems that
inherit biases, inaccuracies, or other risks from their underlying models
and training data. Our work focuses on the batch-selection mechanism itself
and does not evaluate downstream deployment in safety-critical settings.

\section*{AI Use Statement}

AI systems assisted with drafting and polishing the exposition, carrying
out computational and logical checks, suggesting ideas, and locating
references. The authors independently verified the technical claims,
proofs, experimental results, and citations and take full responsibility
for the contents of the paper.

\section*{Reproducibility Statement}

The implementation of GhostMatch, together with the
experimental scripts, result summaries, timing data,
and figure-generation code, is publicly available at
\url{https://github.com/rvafaee/GhostMatch}.

\section*{Acknowledgments}

Usman A. Khan holds concurrent appointments as a Professor
of Computer Science at Boston College and as an Amazon
Scholar with Amazon Robotics. The work presented in this
paper was conducted at Boston College and is not associated
with Amazon.

\bibliography{iclr2027_conference}

\begin{thebibliography}{23}
\providecommand{\natexlab}[1]{#1}
\providecommand{\url}[1]{\texttt{#1}}
\expandafter\ifx\csname urlstyle\endcsname\relax
  \providecommand{\doi}[1]{doi: #1}\else
  \providecommand{\doi}{doi: \begingroup \urlstyle{rm}\Url}\fi

\bibitem[{AI@Meta}(2024)]{ai2024llama3}
{AI@Meta}.
\newblock Llama 3 model card, 2024.

\bibitem[Bottou et~al.(2018)Bottou, Curtis, and Nocedal]{bottou2018optimization}
L{\'e}on Bottou, Frank~E Curtis, and Jorge Nocedal.
\newblock Optimization methods for large-scale machine learning.
\newblock \emph{SIAM review}, 60\penalty0 (2):\penalty0 223--311, 2018.

\bibitem[Clark et~al.(2020)Clark, Choi, Collins, Garrette, Kwiatkowski, Nikolaev, and Palomaki]{clark2020tydi}
Jonathan~H Clark, Eunsol Choi, Michael Collins, Dan Garrette, Tom Kwiatkowski, Vitaly Nikolaev, and Jennimaria Palomaki.
\newblock Tydi qa: A benchmark for information-seeking question answering in ty pologically di verse languages.
\newblock \emph{Transactions of the Association for Computational Linguistics}, 8:\penalty0 454--470, 2020.

\bibitem[Cornuejols et~al.(1977)Cornuejols, Fisher, and Nemhauser]{cornuejols1977uncapacitated}
Gerard Cornuejols, Marshall Fisher, and George~L Nemhauser.
\newblock On the uncapacitated location problem.
\newblock In \emph{Annals of Discrete Mathematics}, volume~1, pp.\  163--177. Elsevier, 1977.

\bibitem[Ghadimi \& Lan(2013)Ghadimi and Lan]{ghadimi2013stochastic}
Saeed Ghadimi and Guanghui Lan.
\newblock Stochastic first-and zeroth-order methods for nonconvex stochastic programming.
\newblock \emph{SIAM journal on optimization}, 23\penalty0 (4):\penalty0 2341--2368, 2013.

\bibitem[Gliwa et~al.(2019)Gliwa, Mochol, Biesek, and Wawer]{gliwa2019samsum}
Bogdan Gliwa, Iwona Mochol, Maciej Biesek, and Aleksander Wawer.
\newblock Samsum corpus: A human-annotated dialogue dataset for abstractive summarization.
\newblock In \emph{Proceedings of the 2nd Workshop on New Frontiers in Summarization}, pp.\  70--79, 2019.

\bibitem[Hendrycks et~al.(2020)Hendrycks, Burns, Basart, Zou, Mazeika, Song, and Steinhardt]{hendrycks2020measuring}
Dan Hendrycks, Collin Burns, Steven Basart, Andy Zou, Mantas Mazeika, Dawn Song, and Jacob Steinhardt.
\newblock Measuring massive multitask language understanding.
\newblock \emph{arXiv preprint arXiv:2009.03300}, 2020.

\bibitem[Jiang et~al.(2023)Jiang, Sablayrolles, Mensch, Bamford, Chaplot, de~las Casas, Bressand, Lengyel, Lample, Saulnier, Lavaud, Lachaux, Stock, Scao, Lavril, Wang, Lacroix, and Sayed]{jiang2023mistral7b}
Albert~Q. Jiang, Alexandre Sablayrolles, Arthur Mensch, Chris Bamford, Devendra~Singh Chaplot, Diego de~las Casas, Florian Bressand, Gianna Lengyel, Guillaume Lample, Lucile Saulnier, Lélio~Renard Lavaud, Marie-Anne Lachaux, Pierre Stock, Teven~Le Scao, Thibaut Lavril, Thomas Wang, Timothée Lacroix, and William~El Sayed.
\newblock Mistral 7b, 2023.
\newblock URL \url{https://arxiv.org/abs/2310.06825}.

\bibitem[Karimi et~al.(2016)Karimi, Nutini, and Schmidt]{karimi2016linear}
Hamed Karimi, Julie Nutini, and Mark Schmidt.
\newblock Linear convergence of gradient and proximal-gradient methods under the polyak-{\l}ojasiewicz condition.
\newblock In \emph{Joint European conference on machine learning and knowledge discovery in databases}, pp.\  795--811. Springer, 2016.

\bibitem[Katharopoulos \& Fleuret(2018)Katharopoulos and Fleuret]{katharopoulos2018not}
Angelos Katharopoulos and Fran{\c{c}}ois Fleuret.
\newblock Not all samples are created equal: Deep learning with importance sampling.
\newblock In \emph{International conference on machine learning}, pp.\  2525--2534. PMLR, 2018.

\bibitem[Killamsetty et~al.(2021)Killamsetty, Durga, Ramakrishnan, De, and Iyer]{killamsetty2021grad}
Krishnateja Killamsetty, Sivasubramanian Durga, Ganesh Ramakrishnan, Abir De, and Rishabh Iyer.
\newblock Grad-match: Gradient matching based data subset selection for efficient deep model training.
\newblock In \emph{International Conference on Machine Learning}, pp.\  5464--5474. PMLR, 2021.

\bibitem[Loshchilov \& Hutter(2015)Loshchilov and Hutter]{loshchilov2015online}
Ilya Loshchilov and Frank Hutter.
\newblock Online batch selection for faster training of neural networks.
\newblock \emph{arXiv preprint arXiv:1511.06343}, 2015.

\bibitem[{Microsoft Research}(2023)]{phi2}
{Microsoft Research}.
\newblock Phi-2: The surprising power of small language models.
\newblock \url{https://www.microsoft.com/en-us/research/blog/phi-2-the-surprising-power-of-small-language-models/}, 2023.

\bibitem[Mirzasoleiman et~al.(2015)Mirzasoleiman, Badanidiyuru, Karbasi, Vondr{\'a}k, and Krause]{mirzasoleiman2015lazier}
Baharan Mirzasoleiman, Ashwinkumar Badanidiyuru, Amin Karbasi, Jan Vondr{\'a}k, and Andreas Krause.
\newblock Lazier than lazy greedy.
\newblock In \emph{Proceedings of the AAAI Conference on Artificial Intelligence}, 2015.

\bibitem[Mirzasoleiman et~al.(2020)Mirzasoleiman, Bilmes, and Leskovec]{mirzasoleiman2020coresets}
Baharan Mirzasoleiman, Jeff Bilmes, and Jure Leskovec.
\newblock Coresets for data-efficient training of machine learning models.
\newblock In \emph{International Conference on Machine Learning}, pp.\  6950--6960. PMLR, 2020.

\bibitem[Nemhauser et~al.(1978)Nemhauser, Wolsey, and Fisher]{nemhauser1978analysis}
George~L Nemhauser, Laurence~A Wolsey, and Marshall~L Fisher.
\newblock An analysis of approximations for maximizing submodular set functions -- {I}.
\newblock \emph{Mathematical programming}, 14\penalty0 (1):\penalty0 265--294, 1978.

\bibitem[Nguyen et~al.(2025)Nguyen, Yang, Anand, Yang, and Mirzasoleiman]{nguyen2025mini}
Dang Nguyen, Wenhan Yang, Rathul Anand, Yu~Yang, and Baharan Mirzasoleiman.
\newblock Mini-batch coresets for memory-efficient language model training on data mixtures.
\newblock In \emph{International Conference on Learning Representations}, volume 2025, pp.\  82476--82496, 2025.

\bibitem[Taori et~al.(2023)Taori, Gulrajani, Zhang, Dubois, Li, Guestrin, Liang, and Hashimoto]{taori2023stanford}
Rohan Taori, Ishaan Gulrajani, Tianyi Zhang, Yann Dubois, Xuechen Li, Carlos Guestrin, Percy Liang, and Tatsunori~B Hashimoto.
\newblock Stanford alpaca: An instruction-following llama model, 2023.

\bibitem[Touvron et~al.(2023)Touvron, Martin, Stone, Albert, Almahairi, Babaei, Bashlykov, Batra, Bhargava, Bhosale, et~al.]{touvron2023llama}
Hugo Touvron, Louis Martin, Kevin Stone, Peter Albert, Amjad Almahairi, Yasmine Babaei, Nikolay Bashlykov, Soumya Batra, Prajjwal Bhargava, Shruti Bhosale, et~al.
\newblock Llama 2: Open foundation and fine-tuned chat models.
\newblock \emph{arXiv preprint arXiv:2307.09288}, 2023.

\bibitem[Wang et~al.(2024)Wang, Wu, Song, Mittal, and Jia]{wang2024greats}
Jiachen~T Wang, Tong Wu, Dawn Song, Prateek Mittal, and Ruoxi Jia.
\newblock {Greats}: Online selection of high-quality data for llm training in every iteration.
\newblock \emph{Advances in Neural Information Processing Systems}, 37:\penalty0 131197--131223, 2024.

\bibitem[Wang et~al.(2026)Wang, Ouyang, Xu, Hu, Liu, Chen, Zhang, Zheng, Yang, Ren, et~al.]{wang2026opus}
Shaobo Wang, Xuan Ouyang, Tianyi Xu, Yuzheng Hu, Jialin Liu, Guo Chen, Tianyu Zhang, Junhao Zheng, Kexin Yang, Xingzhang Ren, et~al.
\newblock Opus: towards efficient and principled data selection in large language model pre-training in every iteration.
\newblock \emph{arXiv preprint arXiv:2602.05400}, 2026.

\bibitem[Xia et~al.(2024)Xia, Malladi, Gururangan, Arora, and Chen]{xia2024less}
Mengzhou Xia, Sadhika Malladi, Suchin Gururangan, Sanjeev Arora, and Danqi Chen.
\newblock Less: Selecting influential data for targeted instruction tuning.
\newblock \emph{arXiv preprint arXiv:2402.04333}, 2024.

\bibitem[Zhang et~al.(2024)Zhang, Zeng, Wang, and Lu]{zhang2024tinyllama}
Peiyuan Zhang, Guangtao Zeng, Tianduo Wang, and Wei Lu.
\newblock Tinyllama: An open-source small language model.
\newblock \emph{arXiv preprint arXiv:2401.02385}, 2024.

\end{thebibliography}
\bibliographystyle{iclr2027_conference}

\newpage

\appendix

\section*{Appendix Overview}

The appendix is organized as follows.

\begin{itemize}
    \item Appendix~\ref{app:algorithm} presents the complete GhostMatch
    algorithm and its stochastic-greedy variant for larger candidate batches.

    \item Appendix~\ref{app:convergence-proofs} proves the one-step
    descent bound, the general nonconvex convergence theorem, and its
    specialization to GhostMatch.

    \item Appendix~\ref{app:additional-convergence} gives additional
    theoretical results.
    \begin{itemize}
        \item Appendix~\ref{app:pl-convergence} establishes convergence
        under the Polyak--\L{}ojasiewicz condition.
        \item Appendix~\ref{app:diminishing-steps} establishes
        asymptotic stationarity with diminishing step sizes.
        \item Appendix~\ref{app:greedy-representation} connects the
        facility-location approximation guarantee to the representation
        error appearing in the convergence analysis.
    \end{itemize}

    \item Appendix~\ref{app:greats-nonsubmodularity} gives a
    counterexample showing that the GREATS Taylor surrogate is not
    submodular in general.

    \item Appendix~\ref{app:experimental-details} contains additional
    experimental results.
    \begin{itemize}
        \item Appendix~\ref{app:configs-table} summarizes the four
        experimental configurations.
        \item Appendix~\ref{app:ablation-table} reports the full
        exactness ablation.
        \item Appendix~\ref{app:additional-metrics} reports
        complementary evaluation metrics.
        \item Appendix~\ref{app:exactness-dynamics} studies the
        exact-gradient advantage throughout training.
        \item Appendix~\ref{app:extended-horizon} reports
        extended-horizon robustness checks.
    \end{itemize}
\end{itemize}

\section{The GhostMatch Algorithm}
\label{app:algorithm}

Algorithm~\ref{alg:ghostmatch} makes the selection and update procedure
described in Section~\ref{sec:greedy-selection} fully explicit, step
by step, from the ghost-computed Gram matrix through to the final
parameter update.

\begin{algorithm}[h]
\caption{\textsc{GhostMatch}: Validation-Free Gradient Coreset Selection}
\label{alg:ghostmatch}
\begin{algorithmic}[1]

\State \textbf{Input:} current parameters $\mathbf{w}_t$, candidate batch
$\mathsf{B}_t=\{z_1,\ldots,z_b\}$, subset size $k$

\State Compute the candidate-gradient Gram matrix
$\mathbf{K}_t$ using ghost inner products

\State Compute
$d_{t,ij}
=
\sqrt{(\mathbf{K}_t)_{ii}+(\mathbf{K}_t)_{jj}
-2(\mathbf{K}_t)_{ij}}$
for all $i,j\in[b]$

\State Set
$m_t=\max_{i,j\in[b]}d_{t,ij}$ and
$s_{t,ij}=m_t-d_{t,ij}$
\Comment{convert distances to similarities}

\State Define
$F_t(\mathsf{S}) := \sum_{i=1}^{b}\max_{j:\,z_j\in\mathsf{S}} s_{t,ij}$
for any $\mathsf{S}\subseteq\mathsf{B}_t$, with $F_t(\emptyset):=0$
\Comment{see \eqref{eq:facility-location}}

\State Initialize $\mathsf{S}\gets\emptyset$

\For{$r=1,\ldots,k$} \Comment{greedy facility-location selection}
    \State Select
    $j^\star\in
    \arg\max_{j:\,z_j\in\mathsf{B}_t\setminus\mathsf{S}}
    \bigl[
        F_t(\mathsf{S}\cup\{z_j\})-F_t(\mathsf{S})
    \bigr]$
    \State $\mathsf{S}\gets\mathsf{S}\cup\{z_{j^\star}\}$
\EndFor

\For{$i=1,\ldots,b$} \Comment{assign each candidate to its nearest selected example}
    \State
    $\sigma_{\mathsf{S}}(i)
    \in
    \arg\min_{j:\,z_j\in\mathsf{S}} d_{t,ij}$
\EndFor

\For{each $z_j\in\mathsf{S}$} \Comment{weight = number of candidates represented}
    \State
    $\gamma_{t,j}
    \gets
    |\{i\in[b]:\sigma_{\mathsf{S}}(i)=j\}|$
\EndFor

\State Compute
$\widehat{\ell}_t
=
\frac{1}{b}
\sum_{z_j\in\mathsf{S}_t}
\gamma_{t,j}\ell(\mathbf{w}_t,z_j)$
and obtain $\widehat{\mathbf{g}}_t = \nabla_{\mathbf{w}}\widehat{\ell}_t$
via backpropagation on $\widehat{\ell}_t$

\State Compute $\mathbf{w}_{t+1} = \mathbf{w}_t - \eta_t\widehat{\mathbf{g}}_t$
for SGD (or the analogous update for the chosen optimizer)

\State \textbf{Output:} updated parameters $\mathbf{w}_{t+1}$, selected
subset $\mathsf{S}_t=\mathsf{S}$, and weights
$\{\gamma_{t,j}\}_{z_j\in\mathsf{S}_t}$

\end{algorithmic}
\end{algorithm}

\subsection{Stochastic-Greedy Variant for Larger Candidate Batches}
\label{app:stochastic-greedy}

For larger candidate batches, the exact greedy search in
Algorithm~\ref{alg:ghostmatch} can be replaced by stochastic greedy
selection \citep{mirzasoleiman2015lazier}. Rather than evaluating the
marginal gain of every remaining candidate at each greedy step,
stochastic greedy evaluates only a randomly sampled subset. We apply
this procedure directly to GhostMatch's facility-location objective
$F_t$; all subsequent representative assignment, weighting, and
parameter-update steps remain unchanged.

Let $\varepsilon\in(0,1)$ control the approximation-computation
tradeoff and set~\({q = \left\lceil \frac{b}{k}\log\frac{1}{\varepsilon} \right\rceil}\).

At each selection step, we sample at most $q$ currently unselected
candidates and evaluate the facility-location marginal gain only over
this sampled set.

\begin{algorithm}[t]
\caption{\textsc{GhostMatch} with Stochastic-Greedy Selection}
\label{alg:ghostmatch-stochastic}
\begin{algorithmic}[1]

\State \textbf{Input:} current parameters $\mathbf{w}_t$, candidate batch
$\mathsf{B}_t=\{z_1,\ldots,z_b\}$, subset size $k$,
accuracy parameter $\varepsilon\in(0,1)$

\State Compute the candidate-gradient Gram matrix
$\mathbf{K}_t$ using ghost inner products

\State Compute
$d_{t,ij}
=
\sqrt{(\mathbf{K}_t)_{ii}+(\mathbf{K}_t)_{jj}
-2(\mathbf{K}_t)_{ij}}$
for all $i,j\in[b]$

\State Set
$m_t=\max_{i,j\in[b]}d_{t,ij}$ and
$s_{t,ij}=m_t-d_{t,ij}$

\State Define
$F_t(\mathsf{S})
:=
\sum_{i=1}^{b}
\max_{j:\,z_j\in\mathsf{S}}s_{t,ij}$
for nonempty $\mathsf{S}\subseteq\mathsf{B}_t$,
with $F_t(\emptyset):=0$

\State Set
$q\gets
\left\lceil
\frac{b}{k}\log\frac{1}{\varepsilon}
\right\rceil$

\State Initialize $\mathsf{S}\gets\emptyset$

\For{$r=1,\ldots,k$}
    \State Sample uniformly at random
    $\mathsf{R}_r\subseteq\mathsf{B}_t\setminus\mathsf{S}$
    with
    $|\mathsf{R}_r|
    =
    \min\{q,|\mathsf{B}_t\setminus\mathsf{S}|\}$

    \State Select~\({z_{j^\star} \in \arg\max_{z_j\in\mathsf{R}_r} \left[F_t(\mathsf{S}\cup\{z_j\})-F_t(\mathsf{S})\right]}\)
    \State $\mathsf{S}\gets\mathsf{S}\cup\{z_{j^\star}\}$
\EndFor

\For{$i=1,\ldots,b$}
    \State
    $\sigma_{\mathsf{S}}(i)
    \in
    \arg\min_{j:\,z_j\in\mathsf{S}}d_{t,ij}$
\EndFor

\For{each $z_j\in\mathsf{S}$}
    \State
    $\gamma_{t,j}
    \gets
    |\{i\in[b]:\sigma_{\mathsf{S}}(i)=j\}|$
\EndFor

\State Compute
$\widehat{\ell}_t
=
\frac{1}{b}
\sum_{z_j\in\mathsf{S}}
\gamma_{t,j}\ell(\mathbf{w}_t,z_j)$
and obtain
$\widehat{\mathbf{g}}_t
=
\nabla_{\mathbf{w}}\widehat{\ell}_t$
by backpropagation

\State Compute
$\mathbf{w}_{t+1}
=
\mathbf{w}_t-\eta_t\widehat{\mathbf{g}}_t$
for SGD, or the analogous update for the chosen optimizer

\State \textbf{Output:} updated parameters $\mathbf{w}_{t+1}$,
selected subset $\mathsf{S}_t=\mathsf{S}$, and weights
$\{\gamma_{t,j}\}_{z_j\in\mathsf{S}_t}$

\end{algorithmic}
\end{algorithm}

Because $F_t$ is nonnegative, monotone, and submodular, the standard
stochastic-greedy result of \citet{mirzasoleiman2015lazier} applies
directly. If $\mathsf{S}^{\mathrm{SG}}$ denotes the subset returned by
Algorithm~\ref{alg:ghostmatch-stochastic} and $\mathsf{S}^{\star}$ is
an optimal size-$k$ subset, then
\[
    \mathbb{E}\!\left[
        F_t(\mathsf{S}^{\mathrm{SG}})
    \right]
    \ge
    \left(1-\frac{1}{e}-\varepsilon\right)
    F_t(\mathsf{S}^{\star}).
\]
The stochastic-greedy stage requires
$O\!\left(b\log(1/\varepsilon)\right)$ marginal-gain evaluations,
rather than evaluating every remaining candidate at every greedy
iteration \citep{mirzasoleiman2015lazier}. Thus, it provides a
drop-in alternative to the exact greedy stage of GhostMatch when the
candidate batch becomes large, while the gradient representation and
weighted training update remain unchanged.

\section{Proofs for Section~\ref{sec:convergence}}
\label{app:convergence-proofs}

This appendix proves, in order, the three results stated in
Section~\ref{sec:convergence}: the one-step descent bound
(Lemma~\ref{lem:one-step-descent}), its accumulation into a
stationarity guarantee (Theorem~\ref{thm:approximate-gradient-convergence}),
and its specialization to GhostMatch
(Corollary~\ref{cor:ghostmatch-convergence}). Each proof builds
directly on the one before it, so we present them in the same order
the results appear in the main text.

\paragraph{Proof of Lemma~\ref{lem:one-step-descent}.}
The starting point is $L$-smoothness applied to a single step of
\eqref{eq:sgd-approximate-update}, which bounds how much the loss can
change in terms of the update direction actually taken,
\[
    f(\mathbf{w}_{t+1})
    \leq
    f(\mathbf{w}_t)
    -
    \eta_t
    \langle
        \nabla f(\mathbf{w}_t),
        \widehat{\mathbf{g}}_t
    \rangle
    +
    \frac{L\eta_t^2}{2}
    \|\widehat{\mathbf{g}}_t\|^2.
\]
Writing $\widehat{\mathbf{g}}_t = \overline{\mathbf{g}}_t + \mathbf{e}_t$
and taking conditional expectation lets us isolate the true gradient
term using Assumption~\ref{ass:stochastic-gradient},
\[
    \mathbb{E}_t[f(\mathbf{w}_{t+1})]
    \leq\;
    f(\mathbf{w}_t)
    -
    \eta_t\|\nabla f(\mathbf{w}_t)\|^2
    -
    \eta_t
    \mathbb{E}_t
    \langle
        \nabla f(\mathbf{w}_t),
        \mathbf{e}_t
    \rangle
    +
    \frac{L\eta_t^2}{2}
    \mathbb{E}_t
    \|\overline{\mathbf{g}}_t+\mathbf{e}_t\|^2 .
\]
Two standard inequalities clean up the cross term and the norm term.
Cauchy--Schwarz together with Young's inequality gives
\[
    -\langle\nabla f(\mathbf{w}_t),\mathbf{e}_t\rangle
    \leq
    \frac{1}{4}\|\nabla f(\mathbf{w}_t)\|^2
    +
    \|\mathbf{e}_t\|^2,
\]
and expanding the squared norm gives
$\|\overline{\mathbf{g}}_t+\mathbf{e}_t\|^2
\leq
2\|\overline{\mathbf{g}}_t\|^2+2\|\mathbf{e}_t\|^2$.
Conditional unbiasedness (Assumption~\ref{ass:stochastic-gradient})
turns $\mathbb{E}_t\|\overline{\mathbf{g}}_t\|^2$ into a term we can
bound directly,
\[
    \mathbb{E}_t\|\overline{\mathbf{g}}_t\|^2
    =
    \|\nabla f(\mathbf{w}_t)\|^2
    +
    \mathbb{E}_t
    \|\overline{\mathbf{g}}_t-\nabla f(\mathbf{w}_t)\|^2
    \leq
    \|\nabla f(\mathbf{w}_t)\|^2+\frac{\sigma^2}{b}.
\]
Substituting all three bounds back in collects every $\|\nabla f(\mathbf{w}_t)\|^2$
and every $\mathbb{E}_t[\|\mathbf{e}_t\|^2]$ term on one side,
\[
    \mathbb{E}_t[f(\mathbf{w}_{t+1})]
    \leq\;
    f(\mathbf{w}_t)
    -
    \left(
        \frac{3\eta_t}{4}-L\eta_t^2
    \right)
    \|\nabla f(\mathbf{w}_t)\|^2
    +
    \frac{L\eta_t^2\sigma^2}{b}
    +
    (\eta_t+L\eta_t^2)
    \mathbb{E}_t[\|\mathbf{e}_t\|^2].
\]
The step-size restriction $\eta_t\leq1/(4L)$ is exactly what is needed
to simplify the two remaining coefficients: it gives
$3\eta_t/4-L\eta_t^2\geq\eta_t/2$ and $\eta_t+L\eta_t^2\leq5\eta_t/4$,
and substituting these two facts in proves \eqref{eq:one-step-descent}.
\hfill$\square$

\paragraph{Proof of Theorem~\ref{thm:approximate-gradient-convergence}.}
The one-step bound above holds at every iteration. Summing it over
${t=0,\ldots,T-1}$, after taking total expectation via the tower
property, gives
\[
    \frac{1}{2}
    \sum_{t=0}^{T-1}
    \eta_t\,
    \mathbb{E}\|\nabla f(\mathbf{w}_t)\|^2
    \leq\;
    f(\mathbf{w}_0)
    -
    \mathbb{E}[f(\mathbf{w}_T)]
    +
    \frac{L\sigma^2}{b}
    \sum_{t=0}^{T-1}\eta_t^2
    +
    \frac{5}{4}
    \sum_{t=0}^{T-1}
    \eta_t\,
    \mathbb{E}\|\mathbf{e}_t\|^2 .
\]
This uses the fact that the loss terms on the right of the one-step
bound telescope: summing $\mathbb{E}[f(\mathbf{w}_t)] - \mathbb{E}[f(\mathbf{w}_{t+1})]$
over consecutive iterations cancels every intermediate term, leaving
only $f(\mathbf{w}_0) - \mathbb{E}[f(\mathbf{w}_T)]$. Since
$f(\mathbf{w}_T)\geq f_\star$ by Assumption~\ref{ass:smoothness}, this
quantity is bounded by ${\Delta_f := f(\mathbf{w}_0)-f_\star}$. Dividing
through by $\frac{1}{2}\sum_{t=0}^{T-1}\eta_t$ gives
\eqref{eq:approximate-gradient-convergence}.
\hfill$\square$

\paragraph{Proof of Corollary~\ref{cor:ghostmatch-convergence}.}
This is where GhostMatch's own guarantee enters. Everything up to
Theorem~\ref{thm:approximate-gradient-convergence} holds for an
arbitrary selection error $\mathbf{e}_t$; GhostMatch's contribution is
supplying an explicit bound on that error through
\eqref{eq:selection-error-bound}, $\|\mathbf{e}_t\|^2 \leq c_t(\mathsf{S}_t)^2/b^2$,
which holds for every realization of the candidate batch, not just in
expectation. Substituting this bound directly into
Theorem~\ref{thm:approximate-gradient-convergence} in place of
$\mathbb{E}\|\mathbf{e}_t\|^2$ yields \eqref{eq:ghostmatch-convergence}.
\hfill$\square$

\section{Additional Convergence Results}
\label{app:additional-convergence}

This appendix develops several consequences of the convergence analysis
in Section~\ref{sec:convergence}. We first strengthen the convergence
result under the Polyak--\L{}ojasiewicz condition. We then establish
asymptotic stationarity under diminishing step sizes and finally connect
the facility-location approximation guarantee to the representation cost
that appears in the GhostMatch convergence bound.

\subsection{Convergence Under the Polyak--\L{}ojasiewicz Condition}
\label{app:pl-convergence}

We first consider objectives satisfying the Polyak--\L{}ojasiewicz
condition \cite{karimi2016linear}.

\begin{assumption}[Polyak--\L{}ojasiewicz condition]
\label{ass:pl}
There exists $\mu>0$ such that, for every $\mathbf{w}$,
\[
    \|\nabla f(\mathbf{w})\|^2
    \geq
    2\mu\bigl(f(\mathbf{w})-f_\star\bigr).
\]
\end{assumption}
The PL condition does not require $f$ to be convex. It instead relates
the gradient norm directly to objective suboptimality. Combined with
Lemma~\ref{lem:one-step-descent}, this converts the one-step descent
bound into a contraction up to the two error sources already identified
in Section~\ref{sec:convergence}, candidate-batch sampling and subset
representation error.

Recall from \eqref{eq:selection-error-bound} that
\[
    \|\mathbf{e}_t\|
    \leq
    \rho_t,
    \qquad
    \rho_t
    :=
    \frac{c_t(\mathsf{S}_t)}{b}.
\]

\begin{theorem}[PL convergence of GhostMatch]
\label{thm:ghostmatch-pl}
Suppose Assumptions~\ref{ass:smoothness},
\ref{ass:stochastic-gradient}, and~\ref{ass:pl} hold.
Assume that GhostMatch uses a constant step size satisfying
\[
    0<\eta
    \leq
    \min\left\{
        \frac{1}{4L},
        \frac{1}{\mu}
    \right\},
\]
and that its normalized representation error satisfies
\[
    \mathbb{E}\bigl[\rho_t^2\bigr]
    \leq
    \delta^2
    \qquad
    \text{for all }t.
\]
Then
\begin{equation}
    \mathbb{E}
    \bigl[f(\mathbf{w}_T)-f_\star\bigr]
    \leq\;
    (1-\mu\eta)^T\Delta_f
    +
    \bigl(1-(1-\mu\eta)^T\bigr)
    \left(
        \frac{L\eta\sigma^2}{\mu b}
        +
        \frac{5\delta^2}{4\mu}
    \right),
\label{eq:ghostmatch-pl}
\end{equation}
where
$\Delta_f=f(\mathbf{w}_0)-f_\star$.
Consequently,
\begin{equation}
    \limsup_{T\rightarrow\infty}
    \mathbb{E}
    \bigl[f(\mathbf{w}_T)-f_\star\bigr]
    \leq
    \frac{L\eta\sigma^2}{\mu b}
    +
    \frac{5\delta^2}{4\mu}.
    \label{eq:ghostmatch-pl-floor}
\end{equation}
\end{theorem}

\paragraph{Proof.}
Lemma~\ref{lem:one-step-descent} gives
\[
\begin{aligned}
    \mathbb{E}_t[f(\mathbf{w}_{t+1})]
    \leq\;&
    f(\mathbf{w}_t)
    -
    \frac{\eta}{2}
    \|\nabla f(\mathbf{w}_t)\|^2
    +
    \frac{L\eta^2\sigma^2}{b}
    +
    \frac{5\eta}{4}
    \mathbb{E}_t
    \bigl[\|\mathbf{e}_t\|^2\bigr].
\end{aligned}
\]
Since
$\|\mathbf{e}_t\|\leq\rho_t$,
\[
\begin{aligned}
    \mathbb{E}_t[f(\mathbf{w}_{t+1})]
    \leq\;&
    f(\mathbf{w}_t)
    -
    \frac{\eta}{2}
    \|\nabla f(\mathbf{w}_t)\|^2
    +
    \frac{L\eta^2\sigma^2}{b}
    +
    \frac{5\eta}{4}
    \mathbb{E}_t[\rho_t^2].
\end{aligned}
\]

Assumption~\ref{ass:pl} implies
\[
    \frac{1}{2}
    \|\nabla f(\mathbf{w}_t)\|^2
    \geq
    \mu
    \bigl(f(\mathbf{w}_t)-f_\star\bigr),
\]
and therefore
\[
    -
    \frac{\eta}{2}
    \|\nabla f(\mathbf{w}_t)\|^2
    \leq
    -
    \mu\eta
    \bigl(f(\mathbf{w}_t)-f_\star\bigr).
\]
Substituting this inequality into the one-step bound and subtracting
$f_\star$ from both sides gives
\[
    \mathbb{E}_t
    \bigl[f(\mathbf{w}_{t+1})-f_\star\bigr]
    \leq\;
    (1-\mu\eta)
    \bigl(f(\mathbf{w}_t)-f_\star\bigr)
    +
    \frac{L\eta^2\sigma^2}{b}
    +
    \frac{5\eta}{4}
    \mathbb{E}_t[\rho_t^2].
\]

Taking total expectation and using
$\mathbb{E}[\rho_t^2]\leq\delta^2$ yields
\[
    \mathbb{E}
    \bigl[f(\mathbf{w}_{t+1})-f_\star\bigr]
    \leq\;
    (1-\mu\eta)
    \mathbb{E}
    \bigl[f(\mathbf{w}_t)-f_\star\bigr]
    +
    \frac{L\eta^2\sigma^2}{b}
    +
    \frac{5\eta}{4}\delta^2.
\]

Define
\[
    q:=1-\mu\eta,
    \qquad
    r:=
    \frac{L\eta^2\sigma^2}{b}
    +
    \frac{5\eta}{4}\delta^2.
\]
The step-size assumption ensures $0\leq q<1$. Repeated application of
the preceding recursion therefore gives
\[
\begin{aligned}
    \mathbb{E}
    \bigl[f(\mathbf{w}_T)-f_\star\bigr]
    \leq\;&
    q^T\Delta_f
    +
    r\sum_{r'=0}^{T-1}q^{r'}.
\end{aligned}
\]
The geometric sum satisfies
\[
    \sum_{r'=0}^{T-1}q^{r'}
    =
    \frac{1-q^T}{1-q}
    =
    \frac{1-(1-\mu\eta)^T}{\mu\eta}.
\]
Substituting this identity and the definition of $r$ gives
\eqref{eq:ghostmatch-pl}. Since $0\leq1-\mu\eta<1$,
the geometric factor $(1-\mu\eta)^T$ converges to zero as
$T\rightarrow\infty$, which gives
\eqref{eq:ghostmatch-pl-floor}.
\hfill$\square$

Theorem~\ref{thm:ghostmatch-pl} shows that GhostMatch converges
geometrically to a neighborhood of the optimum under the PL condition.
Candidate-batch stochasticity contributes the term
$L\eta\sigma^2/(\mu b)$, while persistent representation error
contributes $5\delta^2/(4\mu)$. If the selection error vanishes, the second term disappears and the
result reduces to the standard constant-step stochastic gradient
behavior under the PL condition \citep{karimi2016linear}.

\subsection{Asymptotic Stationarity with Diminishing Step Sizes}
\label{app:diminishing-steps}

The constant-step bound in
\eqref{eq:ghostmatch-delta-bound} contains a persistent contribution
from the representation error. We next show that this contribution
vanishes asymptotically when the step sizes decrease in the standard
stochastic approximation regime and the weighted representation error
also vanishes.

\begin{corollary}[Asymptotic stationarity]
\label{cor:ghostmatch-asymptotic}
Suppose Assumptions~\ref{ass:smoothness} and
\ref{ass:stochastic-gradient} hold. Let
$\{\mathbf{w}_t\}_{t\geq0}$ be generated by GhostMatch with deterministic
step sizes satisfying
\[
    0<\eta_t\leq\frac{1}{4L},
    \qquad
    \sum_{t=0}^{\infty}\eta_t=\infty,
    \qquad
    \sum_{t=0}^{\infty}\eta_t^2<\infty.
\]
If
\begin{equation}
    \frac{
        \sum_{t=0}^{T-1}
        \eta_t\,
        \mathbb{E}[\rho_t^2]
    }{
        \sum_{t=0}^{T-1}\eta_t
    }
    \longrightarrow 0
    \qquad
    \text{as }
    \quad
    T\rightarrow\infty,
    \label{eq:vanishing-representation-error}
\end{equation}
then
\begin{equation}
    \frac{
        \sum_{t=0}^{T-1}
        \eta_t\,
        \mathbb{E}
        \|\nabla f(\mathbf{w}_t)\|^2
    }{
        \sum_{t=0}^{T-1}\eta_t
    }
    \longrightarrow 0.
    \label{eq:weighted-stationarity}
\end{equation}
\end{corollary}

\paragraph{Proof.}
Corollary~\ref{cor:ghostmatch-convergence} and
$\rho_t=c_t(\mathsf{S}_t)/b$ give
\[
    \frac{
        \sum_{t=0}^{T-1}
        \eta_t\,
        \mathbb{E}\|\nabla f(\mathbf{w}_t)\|^2
    }{
        \sum_{t=0}^{T-1}\eta_t
    }
    \leq\;
    \frac{2\Delta_f}
    {\sum_{t=0}^{T-1}\eta_t}
    +
    \frac{2L\sigma^2}{b}
    \frac{
        \sum_{t=0}^{T-1}\eta_t^2
    }{
        \sum_{t=0}^{T-1}\eta_t
    }
    +
    \frac{5}{2}
    \frac{
        \sum_{t=0}^{T-1}
        \eta_t\,\mathbb{E}[\rho_t^2]
    }{
        \sum_{t=0}^{T-1}\eta_t
    }.
\]
Each term on the right converges to zero. The first term vanishes
because
$\sum_t\eta_t=\infty$.
For the second term,
$\sum_t\eta_t^2<\infty$ implies that its numerator converges to a finite
value, while
$\sum_t\eta_t=\infty$ makes its denominator diverge. The third term
vanishes by assumption
\eqref{eq:vanishing-representation-error}.
The entire right-hand side therefore converges to zero.
The left-hand side is nonnegative, so the squeeze theorem gives
\eqref{eq:weighted-stationarity}.
\hfill$\square$

Condition~\eqref{eq:vanishing-representation-error} holds, in
particular, whenever~\({\mathbb{E}[\rho_t^2]\longrightarrow0}\).

Indeed, a sequence converging to zero also has a weighted average
converging to zero when the weights are positive and their cumulative
sum diverges.

The stationarity statement also has the standard random-iterate
interpretation. Let
${R_T\in\{0,\ldots,T-1\}}$ be drawn according to
\[
    \mathbb{P}(R_T=t)
    =
    \frac{\eta_t}
    {\sum_{s=0}^{T-1}\eta_s}.
\]
Then
\[
    \mathbb{E}
    \|\nabla f(\mathbf{w}_{R_T})\|^2
    =
    \sum_{t=0}^{T-1}
    \frac{\eta_t}
    {\sum_{s=0}^{T-1}\eta_s}
    \mathbb{E}
    \|\nabla f(\mathbf{w}_t)\|^2
    =
    \frac{
        \sum_{t=0}^{T-1}
        \eta_t\,
        \mathbb{E}\|\nabla f(\mathbf{w}_t)\|^2
    }{
        \sum_{t=0}^{T-1}\eta_t
    }
    \longrightarrow0.
\]
Thus, when the gradient representation error becomes asymptotically
negligible, GhostMatch recovers first-order stationarity in the usual
weighted-iterate sense.

\subsection{From the Submodular Guarantee to Representation Error}
\label{app:greedy-representation}

The convergence results depend on the representation cost
$c_t(\mathsf{S}_t)$ achieved by the selected subset. We now relate this
cost to the classical approximation guarantee for greedy
facility-location maximization.

Let
\[
    \mathsf{S}_t^\star
    \in
    \arg\min_{\substack{
        \mathsf{S}\subseteq\mathsf{B}_t\\
        |\mathsf{S}|=k
    }}
    c_t(\mathsf{S}),
\]
denote an optimal size-$k$ subset for the representation cost, where
$k\geq1$, and let
$\mathsf{S}_t^{\mathrm{G}}$
denote the size-$k$ subset returned by greedy maximization of $F_t$.
Because~\({F_t(\mathsf{S}) = bm_t-c_t(\mathsf{S})}\),
for every nonempty subset, $\mathsf{S}_t^\star$ also maximizes
$F_t$ among all size-$k$ subsets.

\begin{proposition}[Representation cost of greedy selection]
\label{prop:greedy-representation}
The greedy subset satisfies
\begin{equation}
    c_t(\mathsf{S}_t^{\mathrm{G}})
    \leq
    \frac{bm_t}{e}
    +
    \left(1-\frac{1}{e}\right)
    c_t(\mathsf{S}_t^\star).
    \label{eq:greedy-representation-cost}
\end{equation}
\end{proposition}

\paragraph{Proof.}
Since $F_t$ is normalized, monotone, and submodular, the classical
greedy guarantee under a cardinality constraint gives
\cite{nemhauser1978analysis}
\[
    F_t(\mathsf{S}_t^{\mathrm{G}})
    \geq
    \left(1-\frac{1}{e}\right)
    F_t(\mathsf{S}_t^\star).
\]
Using
$F_t(\mathsf{S})=bm_t-c_t(\mathsf{S})$
for the two nonempty size-$k$ subsets gives
\[
\begin{aligned}
    bm_t-c_t(\mathsf{S}_t^{\mathrm{G}})
    &\geq
    \left(1-\frac{1}{e}\right)
    \left(
        bm_t-c_t(\mathsf{S}_t^\star)
    \right).
\end{aligned}
\]
Rearranging,
\[
    c_t(\mathsf{S}_t^{\mathrm{G}})
    \leq
    bm_t
    -
    \left(1-\frac{1}{e}\right)
    \left(
        bm_t-c_t(\mathsf{S}_t^\star)
    \right)
    =
    \frac{bm_t}{e}
    +
    \left(1-\frac{1}{e}\right)
    c_t(\mathsf{S}_t^\star),
\]
which proves \eqref{eq:greedy-representation-cost}.
\hfill$\square$

The bound deserves a careful interpretation. Greedy selection provides
a multiplicative approximation guarantee for the facility-location
value $F_t$, not directly for the representation cost $c_t$. The two
quantities differ by the constant shift $bm_t$,~\({F_t(\mathsf{S}) = bm_t-c_t(\mathsf{S})}\),
and this shift produces the additive term $bm_t/e$ in
\eqref{eq:greedy-representation-cost}. Therefore, the classical
$(1-1/e)$ guarantee does not imply
\[
    c_t(\mathsf{S}_t^{\mathrm{G}})
    \leq
    \alpha
    c_t(\mathsf{S}_t^\star),
\]
for a universal multiplicative constant $\alpha$.

This distinction is also why the convergence analysis in
Section~\ref{sec:ghostmatch-convergence} is expressed using the actual
representation cost attained by GhostMatch. That cost directly bounds
the selection error through
\eqref{eq:selection-error-bound}, whereas
\eqref{eq:greedy-representation-cost} provides a worst-case consequence
of the facility-location approximation guarantee.

\paragraph{Stochastic greedy selection.}
Algorithm~\ref{alg:ghostmatch-stochastic} replaces exact greedy selection
with stochastic greedy selection \cite{mirzasoleiman2015lazier}. Let~${\varepsilon\in(0,1)}$ denote the stochastic-greedy accuracy
parameter. Conditional on the candidate batch, the standard stochastic-greedy
guarantee gives
\[
    \mathbb{E}_{\mathrm{sg}}
    \bigl[
        F_t(\mathsf{S}_t^{\mathrm{SG}})
    \bigr]
    \geq
    \left(
        1-\frac{1}{e}-\varepsilon
    \right)
    F_t(\mathsf{S}_t^\star),
\]
where $\mathbb{E}_{\mathrm{sg}}$ denotes expectation over the internal
randomness of stochastic greedy. Since every returned subset has
cardinality $k\geq1$,
\[
    c_t(\mathsf{S}_t^{\mathrm{SG}})
    =
    bm_t-F_t(\mathsf{S}_t^{\mathrm{SG}}).
\]
Taking expectation and applying the preceding guarantee yields
\begin{equation}
    \mathbb{E}_{\mathrm{sg}}
    \bigl[
        c_t(\mathsf{S}_t^{\mathrm{SG}})
    \bigr]
    \leq
    \left(
        \frac{1}{e}+\varepsilon
    \right)bm_t
    +
    \left(
        1-\frac{1}{e}-\varepsilon
    \right)
    c_t(\mathsf{S}_t^\star).
\label{eq:stochastic-greedy-representation}
\end{equation}
Thus, Algorithm~\ref{alg:ghostmatch-stochastic} can replace exact greedy
selection without changing the convergence framework. Its approximation
affects the representation cost realized by the selected subset, and that
realized cost enters the convergence bound in exactly the same way.

\section{Non-Submodularity of the GREATS Selection Objective}
\label{app:greats-nonsubmodularity}

We now show that the second-order Taylor surrogate for validation
utility considered by GREATS~\cite{wang2024greats} is not submodular in
general. Consequently, without additional structural assumptions, its
greedy selection rule does not inherit the classical approximation
guarantee for monotone submodular maximization.

Let $\mathsf{B}_t$ denote the candidate training batch and let
$z^{\mathrm{val}}$ denote a validation example. For a subset
$\mathsf{S}\subseteq\mathsf{B}_t$, consider the virtual update
\[
    \widetilde{\mathbf{w}}_{t+1}(\mathsf{S})
    =
    \mathbf{w}_t
    -
    \eta_t
    \sum_{z_j\in\mathsf{S}}
    \mathbf{g}_{t,j},
\]
where~\({\mathbf{g}_{t,j} = \nabla_{\mathbf{w}} \ell(\mathbf{w}_t,z_j)}\).
The improvement in validation loss associated with this virtual update
is
\[
    U_t(\mathsf{S})
    =
    \ell(\mathbf{w}_t,z^{\mathrm{val}})
    -
    \ell(
        \widetilde{\mathbf{w}}_{t+1}(\mathsf{S}),
        z^{\mathrm{val}}
    ).
\]

Define~\({\mathbf{g}_t^{\mathrm{val}} = \nabla_{\mathbf{w}} \ell(\mathbf{w}_t,z^{\mathrm{val}})}\), and~\({\mathbf{H}_t^{\mathrm{val}} = \nabla_{\mathbf{w}}^2 \ell(\mathbf{w}_t,z^{\mathrm{val}})}\).

A second-order Taylor expansion of the validation loss around
$\mathbf{w}_t$ gives the surrogate
\begin{equation}
    \widetilde{U}_t(\mathsf{S})
    =\;
    \eta_t
    \Big\langle
        \mathbf{g}_t^{\mathrm{val}},
        \sum_{z_j\in\mathsf{S}}\mathbf{g}_{t,j}
    \Big\rangle
    -
    \frac{\eta_t^2}{2}
    \Big(
        \sum_{z_j\in\mathsf{S}}\mathbf{g}_{t,j}
    \Big)^{\!\top}
    \mathbf{H}_t^{\mathrm{val}}
    \Big(
        \sum_{z_j\in\mathsf{S}}\mathbf{g}_{t,j}
    \Big).
\label{eq:greats-taylor-utility}
\end{equation}

\begin{proposition}
\label{prop:greats-nonsubmodular}
There exist a smooth loss function, a candidate batch of size two, and
a validation example for which
$\widetilde{U}_t(\mathsf{S})$
in \eqref{eq:greats-taylor-utility} is not submodular. The conclusion
continues to hold when
$\mathbf{H}_t^{\mathrm{val}}$
is a positive scalar multiple of the identity.
\end{proposition}

\paragraph{Proof.}
Let
$\mathsf{B}_t=\{z_1,z_2\}$,
and abbreviate
$\mathbf{g}_{t,1}$
and
$\mathbf{g}_{t,2}$
by
$\mathbf{g}_1$
and
$\mathbf{g}_2$.
For any set function on a two-element ground set, submodularity requires
\[
    \widetilde{U}_t(\{z_1\})
    +
    \widetilde{U}_t(\{z_2\})
    \geq
    \widetilde{U}_t(\{z_1,z_2\})
    +
    \widetilde{U}_t(\emptyset).
\]

We first evaluate the difference between the two sides. Since
$\widetilde{U}_t(\emptyset)=0$, the linear validation-gradient terms
cancel. Expanding the quadratic term for the two-element set gives
\[
\left(
    \mathbf{g}_1+\mathbf{g}_2
\right)^{\!\top}
\mathbf{H}_t^{\mathrm{val}}
\left(
    \mathbf{g}_1+\mathbf{g}_2
\right) =
\mathbf{g}_1^{\top}
\mathbf{H}_t^{\mathrm{val}}
\mathbf{g}_1
+
\mathbf{g}_2^{\top}
\mathbf{H}_t^{\mathrm{val}}
\mathbf{g}_2
+
2
\mathbf{g}_1^{\top}
\mathbf{H}_t^{\mathrm{val}}
\mathbf{g}_2,
\]
where symmetry of the Hessian has been used. Therefore,
\[
\widetilde{U}_t(\{z_1\})
+
\widetilde{U}_t(\{z_2\})
-
\widetilde{U}_t(\{z_1,z_2\})
-
\widetilde{U}_t(\emptyset)
=
\eta_t^2
\mathbf{g}_1^{\top}
\mathbf{H}_t^{\mathrm{val}}
\mathbf{g}_2.
\]
Thus, for this two-element ground set, submodularity would require~\({\mathbf{g}_1^{\top} \mathbf{H}_t^{\mathrm{val}} \mathbf{g}_2 \geq0}\).

There is no general reason for this condition to hold.
A concrete one-dimensional example establishes the claim. Let the
parameter be $w\in\mathbb{R}$ and take the current iterate to be
$w_t=0$. Define the two candidate losses by
\[
    \ell(w,z_1)
    =
    \frac{1}{2}(w+1)^2,
    \qquad
    \ell(w,z_2)
    =
    \frac{1}{2}(w-1)^2.
\]
Their gradients at $w_t=0$ are~\({g_1=1}\), and~\({g_2=-1}\).
Choose the validation loss
\[
    \ell(w,z^{\mathrm{val}})
    =
    \frac{h}{2}w^2,
    \qquad
    h>0.
\]
At $w_t=0$, its Hessian is~\({H_t^{\mathrm{val}}=h>0}\).
Hence,~\({g_1 H_t^{\mathrm{val}} g_2 = -h < 0}\).

The submodularity difference is therefore
\[
    \widetilde{U}_t(\{z_1\})
    +
    \widetilde{U}_t(\{z_2\})
    -
    \widetilde{U}_t(\{z_1,z_2\})
    -
    \widetilde{U}_t(\emptyset)
    =
    -\eta_t^2 h
    <
    0.
\]
This directly violates the required submodularity inequality.

The example also satisfies the stronger statement in the proposition.
In one dimension, $H_t^{\mathrm{val}}=h$ with $h>0$ is simply a
positive scalar multiple of the identity.
if
\[
    \mathbf{H}_t^{\mathrm{val}}
    =
    \lambda\mathbf{I},
    \qquad
    \lambda>0,
\]
then~\({\mathbf{g}_1^{\top} \mathbf{H}_t^{\mathrm{val}} \mathbf{g}_2 = \lambda \mathbf{g}_1^{\top}\mathbf{g}_2}\).
Any negatively aligned pair of candidate gradients therefore makes the
submodularity difference negative. Thus,
$\widetilde{U}_t$
is not submodular in general.
\hfill$\square$

Proposition~\ref{prop:greats-nonsubmodular} does not imply that greedy
selection is ineffective for GREATS. It establishes only that the
Taylor surrogate in \eqref{eq:greats-taylor-utility} does not generally
satisfy the structural condition required to invoke the classical
$(1-1/e)$ approximation guarantee for monotone submodular maximization
\cite{nemhauser1978analysis}. GhostMatch differs in this respect because
its facility-location objective is monotone and submodular by
construction.

\section{Additional Experimental Details}
\label{app:experimental-details}

\subsection{Experimental Configurations}
\label{app:configs-table}

Table~\ref{tab:configs} summarizes the model, fine-tuning dataset, and
evaluation dataset used in each of the four experimental configurations
reported in Section~\ref{sec:experiments}.

\begin{table}[t]
\centering
\caption{Model, fine-tuning dataset, and evaluation dataset for the four
experimental configurations.}
\label{tab:configs}
\resizebox{\linewidth}{!}{%
\begin{tabular}{lll}
\toprule
Model & Fine-Tuning Dataset & Evaluation Dataset \\
\midrule
TinyLlama-1.1B \citep{zhang2024tinyllama}
    & LESS \citep{xia2024less}
    & MMLU \citep{hendrycks2020measuring} \\
Llama-2-7B \citep{touvron2023llama}
    & LESS
    & MMLU \\
Mistral-7B \citep{jiang2023mistral7b}
    & LESS
    & TyDiQA \citep{clark2020tydi} \\
Llama-3-8B \citep{ai2024llama3}
    & Alpaca \citep{taori2023stanford}
    & SamSum \citep{gliwa2019samsum} \\
\bottomrule
\end{tabular}%
}
\end{table}

\subsection{Full Exactness Ablation Results}
\label{app:ablation-table}

Section~\ref{sec:ablation} isolates the effect of gradient fidelity by
comparing GhostMatch with ZeroOrder. The two methods use the same
facility-location selection rule but construct its gradient geometry
from different signals: GhostMatch uses exact ghost-computed gradient
inner products, whereas ZeroOrder uses a zeroth-order approximation.
Table~\ref{tab:ablation} reports the corresponding configuration-level
results.

\begin{table}[H]
\centering
\caption{GhostMatch versus ZeroOrder on the primary metric of each
configuration. The margin is oriented so that a positive value always
favors GhostMatch.}
\label{tab:ablation}
\begin{tabular}{lcccc}
\toprule
& TinyLlama-1.1B
& Llama-2-7B
& Mistral-7B
& Llama-3-8B \\
& MMLU ppl
& MMLU ppl 
& TyDiQA F1 
& SamSum R1 \\
\midrule
GhostMatch & $5.99$ & $9.73$ & $0.609$ & $0.090$ \\
ZeroOrder  & $6.15$ & $9.95$ & $0.585$ & $0.036$ \\
\midrule
Margin     & $+0.16$ & $+0.22$ & $+0.024$ & $+0.054$ \\
\bottomrule
\end{tabular}%
\end{table}

The advantage is also consistent at the individual-run level rather
than arising only after averaging across seeds. As shown in
Table~\ref{tab:ablation-seeds}, GhostMatch outperforms ZeroOrder on the
corresponding primary metric in every matched final evaluation:
$6/6$ runs for TinyLlama-1.1B, $6/6$ for Llama-2-7B, $2/2$ for
Mistral-7B, and $2/2$ for Llama-3-8B, for a total of $16/16$ matched
runs. This provides additional evidence that the improvement observed
in Section~\ref{sec:ablation} is consistent across the evaluated
configurations rather than being driven by a small number of seeds.

\begin{table}[H]
\centering
\caption{Seed-level consistency of the exactness ablation. A win
indicates that GhostMatch achieves a better final value than ZeroOrder
on the primary metric used for that configuration.}
\label{tab:ablation-seeds}
\begin{tabular}{lcc}
\toprule
Configuration & Matched Runs & GhostMatch Wins \\
\midrule
TinyLlama-1.1B / MMLU & $6$ & $6/6$ \\
Llama-2-7B / MMLU     & $6$ & $6/6$ \\
Mistral-7B / TyDiQA   & $2$ & $2/2$ \\
Llama-3-8B / SamSum   & $2$ & $2/2$ \\
\midrule
Total                 & $16$ & $16/16$ \\
\bottomrule
\end{tabular}
\end{table}

\subsection{Additional Evaluation Metrics}
\label{app:additional-metrics}

The main experiments in Section~\ref{sec:experiments} report one primary
metric for each configuration. For completeness, we also report
complementary metrics from the same evaluation runs to assess whether
the main conclusions are sensitive to the choice of primary metric.

For the two MMLU configurations, Table~\ref{tab:mmlu-accuracy} reports
classification accuracy in addition to the answer perplexity used in
the main results. On Llama-2-7B, GhostMatch attains the highest mean
MMLU accuracy among the five methods despite using no held-out
validation data.

\begin{table}[H]
\centering
\caption{MMLU accuracy (\%) for the two MMLU configurations. Values are
mean $\pm$ standard deviation over the corresponding evaluation runs.}
\label{tab:mmlu-accuracy}
\begin{tabular}{lcc}
\toprule
Method & TinyLlama-1.1B & Llama-2-7B \\
\midrule
Regular
    & $23.33 \pm 1.15$
    & $56.67 \pm 2.31$ \\
GREATS
    & $24.67 \pm 0.58$
    & $56.33 \pm 0.58$ \\
GhostMatch
    & $23.33 \pm 0.58$
    & \textbf{$57.67 \pm 1.15$} \\
OPUS
    & \textbf{$25.00 \pm 0.00$}
    & $56.00 \pm 0.00$ \\
ZeroOrder
    & $23.00 \pm 0.00$
    & $56.33 \pm 0.58$ \\
\bottomrule
\end{tabular}
\end{table}

Thus, at the 300-step horizon used in the main experiments, the
Llama-3-8B configuration remains a cold-start regime in which subset
selection does not yet outperform full-batch training, and the
exact-gradient ablation is not specific to the choice of ROUGE-1.

\begin{table}[H]
\centering
\caption{Additional SamSum evaluation metrics for the Llama-3-8B
configuration.}
\label{tab:samsum-additional}
\begin{tabular}{lccc}
\toprule
Method & ROUGE-1 & ROUGE-2 & ROUGE-L \\
\midrule
Regular    & $0.1740$ & $0.0570$ & $0.1321$ \\
GREATS     & $0.1324$ & $0.0377$ & $0.1002$ \\
GhostMatch & $0.0902$ & $0.0231$ & $0.0680$ \\
OPUS       & $0.1562$ & $0.0486$ & $0.1181$ \\
ZeroOrder  & $0.0358$ & $0.0092$ & $0.0268$ \\
\bottomrule
\end{tabular}
\end{table}

\subsection{Exactness Advantage Throughout Training}
\label{app:exactness-dynamics}

\begin{figure}[H]
\centering
\includegraphics[width=0.75\linewidth]{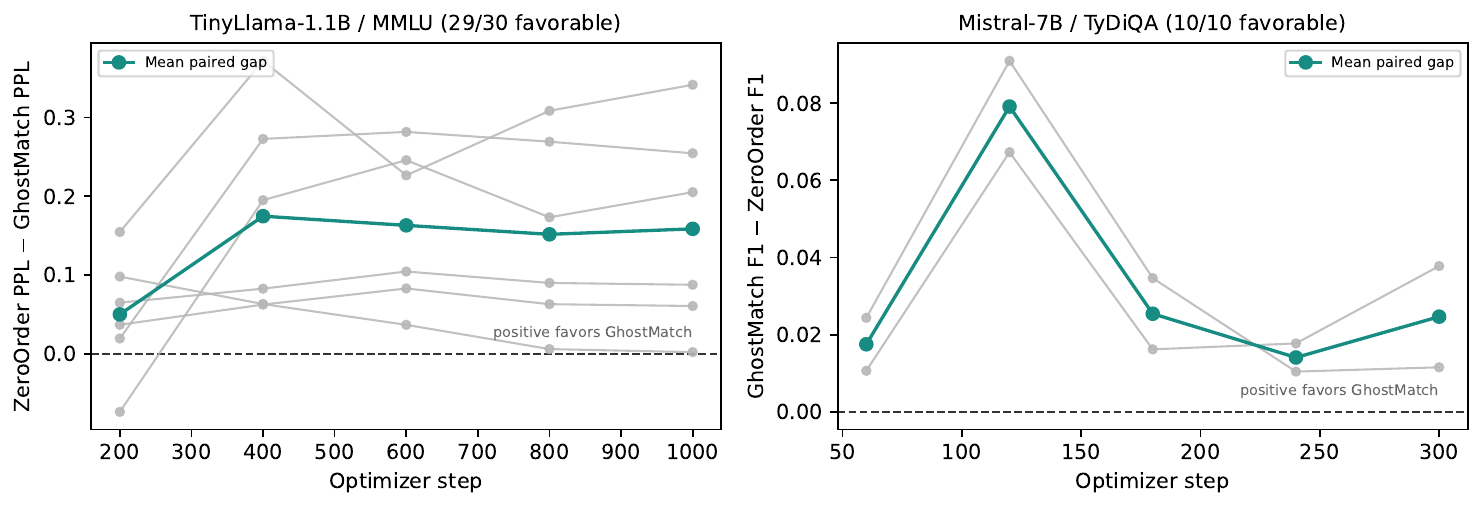}
\caption{Exact-gradient advantage throughout training. Each thin curve
corresponds to a matched subject--seed pair for TinyLlama-1.1B or a
matched seed for Mistral-7B, and the thick curve shows the mean paired
gap. For TinyLlama, the gap is ZeroOrder test perplexity minus
GhostMatch test perplexity; for Mistral, it is GhostMatch F1 minus
ZeroOrder F1. Positive values therefore favor GhostMatch in both
panels. Excluding the shared step-$0$ initialization, GhostMatch is
better in $29/30$ TinyLlama comparisons and $10/10$ Mistral
comparisons, for $39/40$ paired checkpoint comparisons overall.}
\label{fig:exactness-over-training}
\end{figure}

The endpoint advantage in Table~\ref{tab:ablation-seeds} is also
visible throughout training. Figure~\ref{fig:exactness-over-training}
plots the paired performance difference between GhostMatch and
ZeroOrder at every saved nonzero evaluation checkpoint. For
TinyLlama-1.1B, the comparison includes two MMLU subjects and three
seeds per subject, giving six matched trajectories and five checkpoints
per trajectory. GhostMatch achieves lower test perplexity in $29$ of
the $30$ paired checkpoint comparisons. For Mistral-7B on TyDiQA,
GhostMatch achieves higher F1 in all $10$ paired comparisons across
two seeds and five checkpoints. Overall, $39$ of $40$ available
checkpoint-level comparisons favor GhostMatch.

The single exception occurs at the first nonzero TinyLlama checkpoint
for one subject--seed pair; all subsequent comparisons for that run
favor GhostMatch. Thus, the final improvements in
Table~\ref{tab:ablation} generally reflect an advantage that persists
during optimization rather than one that appears only at the final
checkpoint.

\section{Extended-Horizon Robustness Checks}
\label{app:extended-horizon}

Table~\ref{tab:main_results} reports performance at the training horizons
used throughout the main experiments, namely 1000 optimizer steps for the
MMLU settings and 300 steps for TyDiQA and SamSum. These budgets provide
the comparisons used in the main text, but they leave open whether the
observed differences are specific to those horizons or persist under
longer training. This question is particularly relevant for the cold-start
setting in Section~\ref{sec:failure_mode}, where training on the full
candidate batch outperforms every subset-selection method at step 300.
We therefore extend training to 3000 steps for MMLU and TyDiQA and to
1000 steps for SamSum, while leaving the remaining hyperparameters
unchanged. The MMLU experiments retain the three-seed protocol used in
the main experiments, while the extended TyDiQA and SamSum experiments
use three seeds rather than the two reported in Table~\ref{tab:main_results}.
Because these experiments contain only three seeds, small differences
between closely clustered methods should be interpreted qualitatively
rather than as statistically significant rankings.

\subsection{MMLU Under Longer Training}

\begin{figure}[H]
\centering
\includegraphics[width=\linewidth]{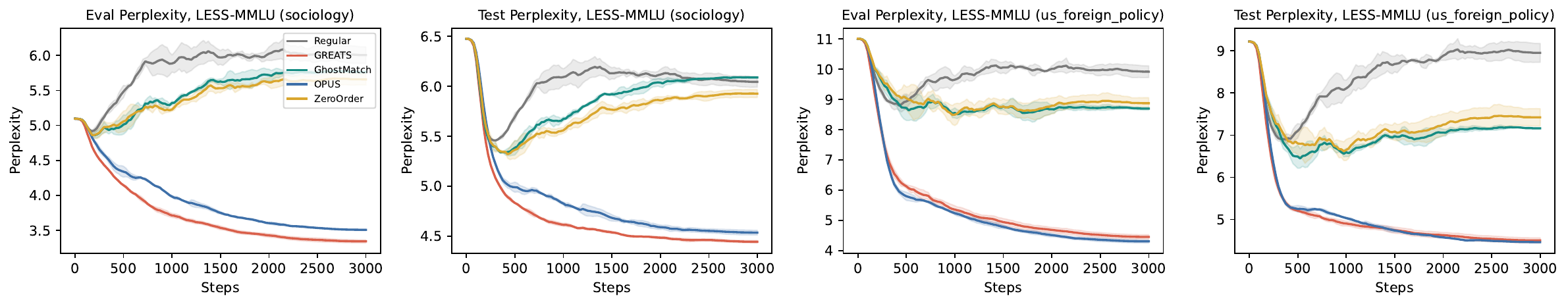}
\caption{Extended-horizon MMLU trajectories at learning rate
$2\times10^{-5}$, continued to 3000 optimizer steps. Curves show the
mean over three seeds and shaded regions show one standard deviation.
The first two panels report evaluation and test perplexity on sociology,
and the final two panels report the corresponding quantities on
U.S. foreign policy.}
\label{fig:mmlu-extended}
\end{figure}

At the learning rate used in the main comparison, the broad MMLU
ordering remains stable under substantially longer training.
At step 3000, averaging test perplexity across sociology and
U.S. foreign policy gives GREATS at $4.47$, OPUS at $4.50$,
GhostMatch at $6.62$, ZeroOrder at $6.68$, and Regular at $7.50$.
Thus, the same ordering observed at the shorter horizon persists after
three times as many optimizer steps. In particular, the
validation-directed methods retain their advantage, while GhostMatch
continues to outperform both ZeroOrder and full-candidate-batch training
at this learning rate.

\begin{figure}[H]
\centering
\includegraphics[width=\linewidth]{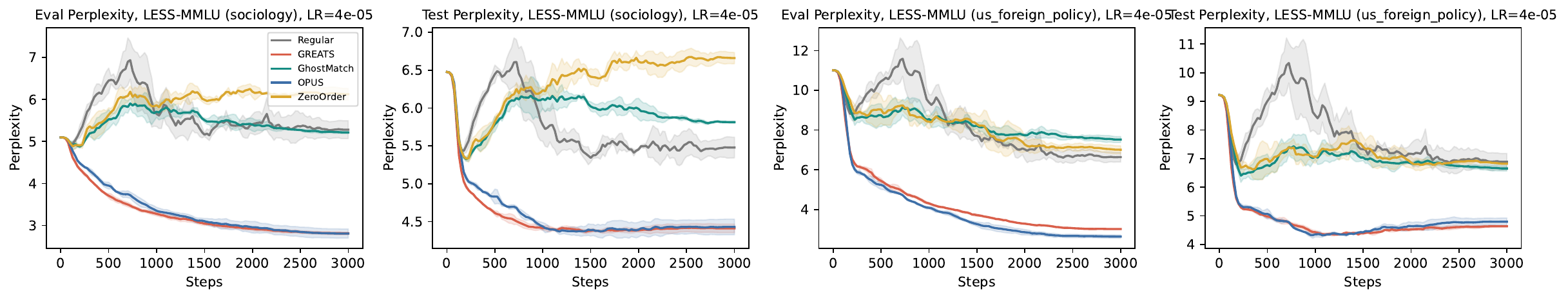}
\caption{Extended-horizon MMLU trajectories at learning rate
$4\times10^{-5}$, continued to 3000 optimizer steps. Curves show the
mean over three seeds and shaded regions show one standard deviation.}
\label{fig:mmlu-extended-lr4e5}
\end{figure}

Figure~\ref{fig:mmlu-extended-lr4e5} repeats the extended experiment
after doubling the learning rate to $4\times10^{-5}$. GREATS and OPUS
remain the two strongest methods, with average test perplexities of
$4.52$ and $4.61$, respectively. Regular and GhostMatch are closely
grouped at $6.18$ and $6.23$, followed by ZeroOrder at $6.74$.
The exact ordering among the validation-free methods therefore depends
somewhat on the learning rate, but the main qualitative conclusion is
unchanged. Longer training does not erase the separation between the
validation-directed methods and the remaining methods, and the
extended trajectories do not indicate that the main MMLU comparison is
an artifact of stopping at 1000 steps.

\subsection{TyDiQA Under Longer Training}

\begin{figure}[H]
\centering
\includegraphics[width=0.45\linewidth]{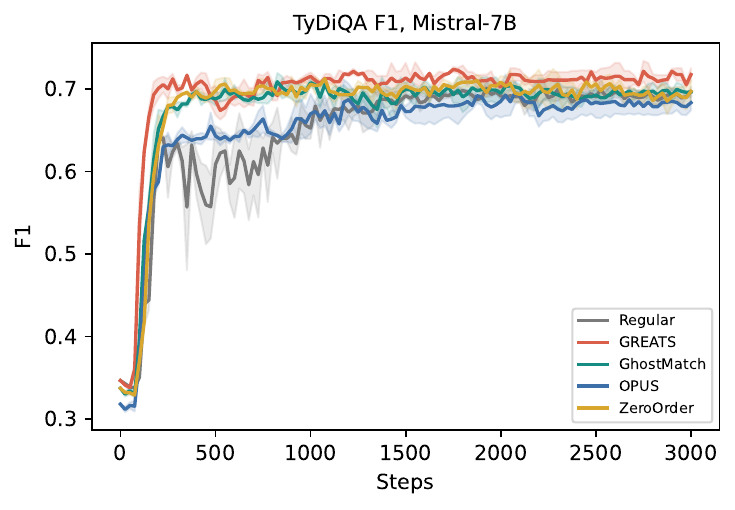}
\caption{TyDiQA F1 on Mistral-7B extended from 300 to 3000 optimizer
steps. Curves show the mean over three seeds and shaded regions show one
standard deviation.}
\label{fig:tydiqa-extended}
\end{figure}

The TyDiQA trajectories show a different effect. At the 300-step
horizon used in the main text, performance spans approximately $0.14$
F1 across methods. By step 3000, the spread has narrowed to approximately
$0.034$. GREATS remains highest at $0.717$, while ZeroOrder, Regular,
and GhostMatch finish at $0.697$, $0.696$, and $0.696$, respectively,
and OPUS finishes at $0.683$. The principal extended-horizon observation
is therefore the compression of the performance gaps rather than the
precise ordering inside the final cluster.

This result provides an important qualification to the shorter-horizon
comparison. The differences observed at step 300 are meaningful at that
training budget, but several of them become substantially smaller as
optimization continues. We do not interpret this downstream F1 behavior
as a direct test of the SGD convergence bound in
Section~\ref{sec:convergence}, particularly because the experiments use
an adaptive optimizer. Rather, the extended run shows empirically that
the relative advantage of subset selection can depend strongly on the
training horizon.

\subsection{SamSum and the Cold-Start Effect}

\begin{figure}[H]
\centering
\includegraphics[width=0.45\linewidth]{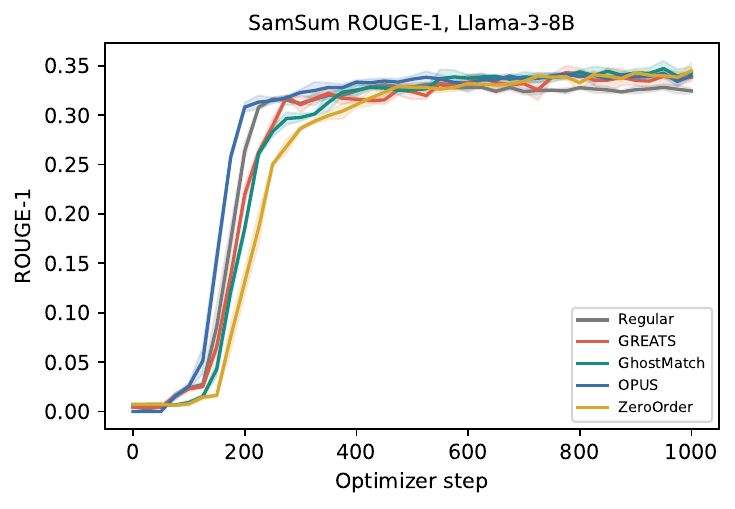}
\caption{SamSum ROUGE-1 on Llama-3-8B extended from 300 to 1000
optimizer steps. Curves show the mean over three seeds and shaded
regions show one standard deviation.}
\label{fig:samsum-extended}
\end{figure}

The extended SamSum experiment directly revisits the boundary case in
Section~\ref{sec:failure_mode}. At step 300, Regular reaches $0.174$
ROUGE-1 and outperforms every method that trains on a selected subset,
while GhostMatch reaches $0.090$. The longer trajectory shows that this
advantage does not persist. At step 1000, ZeroOrder reaches $0.345$,
GhostMatch $0.343$, OPUS $0.340$, GREATS $0.338$, and Regular $0.324$.
All five methods now lie within approximately $0.02$ ROUGE-1, compared
with a spread of approximately $0.14$ at the original horizon.

This behavior strengthens the cold-start interpretation in
Section~\ref{sec:failure_mode}. The short-horizon advantage of using
the entire candidate batch is real at the training budget reported in
the main text, but it is not a persistent disadvantage of subset
selection. Once training progresses beyond the early phase, Regular
loses its initial advantage and the subset-selection methods catch up.
The trajectories remain closely grouped near the end of the extended
run, so we do not treat their exact ordering at step 1000 as an
asymptotic ranking. The more robust conclusion is that the failure mode
observed at step 300 is transient.

\subsection{Summary}

The extended-horizon experiments provide a robustness check on the
training budgets used in Table~\ref{tab:main_results}. On MMLU, the
main ordering at the primary learning rate persists through 3000 steps,
while an additional learning-rate experiment preserves the broader
separation between the validation-directed and validation-free methods.
On TyDiQA, the initially larger performance gaps compress substantially
under longer training. On SamSum, the early advantage of full-candidate-
batch training disappears, supporting the cold-start interpretation in
Section~\ref{sec:failure_mode}. These experiments therefore complement
rather than replace the main results. The shorter horizons remain the
relevant comparison at the training budgets studied in the main text,
while the extended runs show which conclusions remain stable and which
are specific to an earlier stage of optimization.

\end{document}